%% file: main.tex
\documentclass[letterpaper]{article} 
\input{appendix/layout}
\input{body/preamble}

\usepackage{array}
\begin{document}

\input{body/Camera_ready_V1}

\StartExtendedAppendix
\input{appendix/macros}
\title{Appendix}
\author{}
\date{}
\input{appendix/V4}

\end{document}

%% file: appendix/layout.tex
\makeatletter
\let\extended@maketitle\maketitle
\let\extended@@maketitle\@maketitle
\let\extended@section\section
\let\extended@subsection\subsection
\let\extended@subsubsection\subsubsection
\let\extended@paragraph\paragraph
\let\extended@footnoterule\footnoterule
\let\extended@makecol\@makecol
\let\extended@addcontentsline\addcontentsline
\let\extended@ref\ref
\newcounter{extendedtocanchor}

\DeclareRobustCommand{\ExtendedAppendixLink}[2]{%
  \leavevmode
  \pdfstartlink attr{/Border [0 0 0]} goto name{#1}\relax
  \begingroup\color{blue}#2\endgroup
  \pdfendlink
}
\newcommand{\extended@outline}[3]{%
  \begingroup
  \let\protect\@empty
  \def\numberline##1{}%
  \pdfoutline goto name{#1} count #2 {#3}%
  \endgroup
}
\newcommand{\extended@tocline}[3]{%
  \stepcounter{extendedtocanchor}%
  \edef\extended@destination{extended.toc.\arabic{extendedtocanchor}}%
  \pdfdest name{\extended@destination} xyz\relax
  \def\extended@level{#2}%
  \def\extended@sectionname{section}%
  \def\extended@subsectionname{subsection}%
  \ifx\extended@level\extended@sectionname
    \extended@outline{\extended@destination}%
      {\ifcase\value{section}0\or-1\or-3\or-3\else0\fi}{#3}%
  \else\ifx\extended@level\extended@subsectionname
    \extended@outline{\extended@destination}{0}{#3}%
  \fi\fi
  \extended@addcontentsline{#1}{#2}{%
    \protect\ExtendedAppendixLink{\extended@destination}{#3}}%
}
\newcommand{\extended@label}[1]{%
  \extended@originallabel{#1}%
  \pdfdest name{extended.label.#1} xyz\relax
}

\newcommand{\StartExtendedAppendix}{%
  \onecolumn
  \def\@ptsize{1}%
  \def\encodingdefault{OT1}%
  \def\rmdefault{cmr}%
  \def\sfdefault{cmss}%
  \def\ttdefault{cmtt}%
  \def\familydefault{\rmdefault}%
  \def\bfdefault{bx}%
  \nonfrenchspacing
  \makeatletter\input{size11.clo}\makeatother%
  \normalfont\normalsize
  \heavyrulewidth=.08em
  \lightrulewidth=.05em
  \cmidrulewidth=.03em
  \belowrulesep=.65ex
  \aboverulesep=.4ex
  \cmidrulekern=.5em
  \defaultaddspace=.5em
  \setlength{\oddsidemargin}{0pt}%
  \setlength{\evensidemargin}{0pt}%
  \setlength{\topmargin}{-\dimexpr\headheight+\headsep\relax}%
  \setlength{\textwidth}{\dimexpr\paperwidth-2in\relax}%
  \setlength{\textheight}{\dimexpr\paperheight-2in\relax}%
  \setlength{\columnsep}{10pt}%
  \columnwidth=\textwidth
  \linewidth=\textwidth
  \hsize=\textwidth
  \vsize=\textheight
  \@colht=\textheight
  \@colroom=\textheight
  \fussy\raggedbottom
  \let\maketitle\extended@maketitle
  \let\@maketitle\extended@@maketitle
  \let\section\extended@section
  \let\subsection\extended@subsection
  \let\subsubsection\extended@subsubsection
  \let\paragraph\extended@paragraph
  \let\footnoterule\extended@footnoterule
  \let\@makecol\extended@makecol
  \setcounter{secnumdepth}{3}%
  \setcounter{figure}{0}%
  \setcounter{table}{0}%
  \setcounter{equation}{0}%
  \setcounter{footnote}{0}%
  \pagestyle{plain}%
  \let\addcontentsline\extended@tocline
  \let\extended@originallabel\label
  \let\label\extended@label
  \let\ltx@label\extended@label
  \renewcommand{\ref}[1]{\ExtendedAppendixLink{extended.label.##1}{\extended@ref{##1}}}%
}
\makeatother

%% file: body/preamble.tex
\usepackage{aaai2027}
\usepackage[hyphens]{url}  
\usepackage{graphicx} 
\usepackage{natbib}  
\usepackage{caption} 
\usepackage{algorithm}
\usepackage{algorithmic}
\usepackage{amssymb}
\usepackage{amsmath}

\usepackage{booktabs}
\usepackage{multirow}

\usepackage{subcaption}
\usepackage{newfloat}
\usepackage{listings}
\DeclareCaptionStyle{ruled}{labelfont=normalfont,labelsep=colon,strut=off} 
\floatstyle{ruled}
\newfloat{listing}{tb}{lst}{}
\floatname{listing}{Listing}

\title{Robust 3D Spatial Reasoning under Point-Cloud Degradation:
From Diagnosis to Geometry-Anchored Visual Token Restoration}

\author{
    Chao Hu\textsuperscript{\rm 1,\rm 2},
    Guanlin Wu\textsuperscript{\rm 2},
    Yueling Che\textsuperscript{\rm 1}\corresponding,
    Jie Xu\textsuperscript{\rm 2}\corresponding
}

\affiliations{
    \textsuperscript{\rm 1}College of Computer Science and Software Engineering,
    Shenzhen University, Shenzhen, China\\
    \textsuperscript{\rm 2}School of Science and Engineering,
    The Chinese University of Hong Kong, Shenzhen, Shenzhen, China\\
    chaohu@link.cuhk.edu.cn,
    guanlinwu1@link.cuhk.edu.cn,
    yuelingche@szu.edu.cn,
    xujie@cuhk.edu.cn
}

%% file: body/Camera_ready_V1.tex
\maketitle

\begin{abstract}
Real-world point clouds are often noisy or sparse, as well as incomplete,
which can distort the object positions and geometric relations required for
spatial reasoning. However, most three-dimensional large multimodal models
(3D-LMMs) are evaluated only on clean point clouds, leaving their reliability
under practical sensing degradation largely unknown. We therefore investigate
two key questions: how different point-cloud degradations cause failures
in 3D spatial reasoning, and whether the corrupted visual tokens can be
restored without retraining the original 3D-LMM. To answer these questions, we introduce SQA3D-C, a controlled degradation
benchmark for situated 3D question answering, and GeoAnchor, a
query-independent adapter that repairs decoder-facing visual tokens while
keeping the original model frozen. Across representative backbones, SQA3D-C
reveals markedly different robustness profiles: local coordinate distortion
is more damaging than aggressive sparsification, while stronger clean
performance does not necessarily imply greater robustness. Across 15
degradation settings, GeoAnchor recovers 21.7\% of the exact-match (EM) loss
and 22.4\% of the relaxed exact-match (EM-R) loss while preserving clean
performance. Without domain-specific tuning, it further yields relative EM
gains of 5.5\% on ARKitScenes-SQA and 9.6\% on MMVR-SQA, which respectively evaluate
transfer to imprecise mobile-device point clouds and radar point clouds. These results
establish decoder-facing token evidence as a more direct intervention target
for robust 3D spatial reasoning.
\end{abstract}

\begin{links}
    \link{Project}{https://ihuchao.github.io/SQA3D-C/}
\end{links}


\section{Introduction}
\label{sec:introduction}

Three-dimensional (3D) large multimodal models (3D-LMMs) are increasingly used for embodied spatial reasoning, where language must be grounded in 3D scenes to infer object relations for action-oriented interaction. Recent grounding and question-answering benchmarks establish this setting by pairing 3D scenes with language queries~\cite{scanrefer,referit3d,scanqa,sqa3d}. Building on them, modern 3D-LMMs employ point-cloud encoders and modality projectors to convert geometric observations into large language model (LLM)-compatible visual tokens~\cite{pointllm,threed_llm,chat3d,leo}. However, these models are typically developed and evaluated on clean or
well-preprocessed point clouds. This assumption is especially problematic for
spatial reasoning, where correct answers depend not only on recognizing the
relevant objects but also on preserving their relative geometry. Point-cloud
degradation may leave object-level semantics recognizable while perturbing the
token anchors and local neighborhoods that encode spatial relations, causing
the frozen decoder to receive plausible object evidence but unreliable
relational evidence. Clean-only evaluation may therefore overestimate
reasoning robustness under practical sensing degradation.

\begin{figure}[t]
    \centering
    \includegraphics[width=\columnwidth]{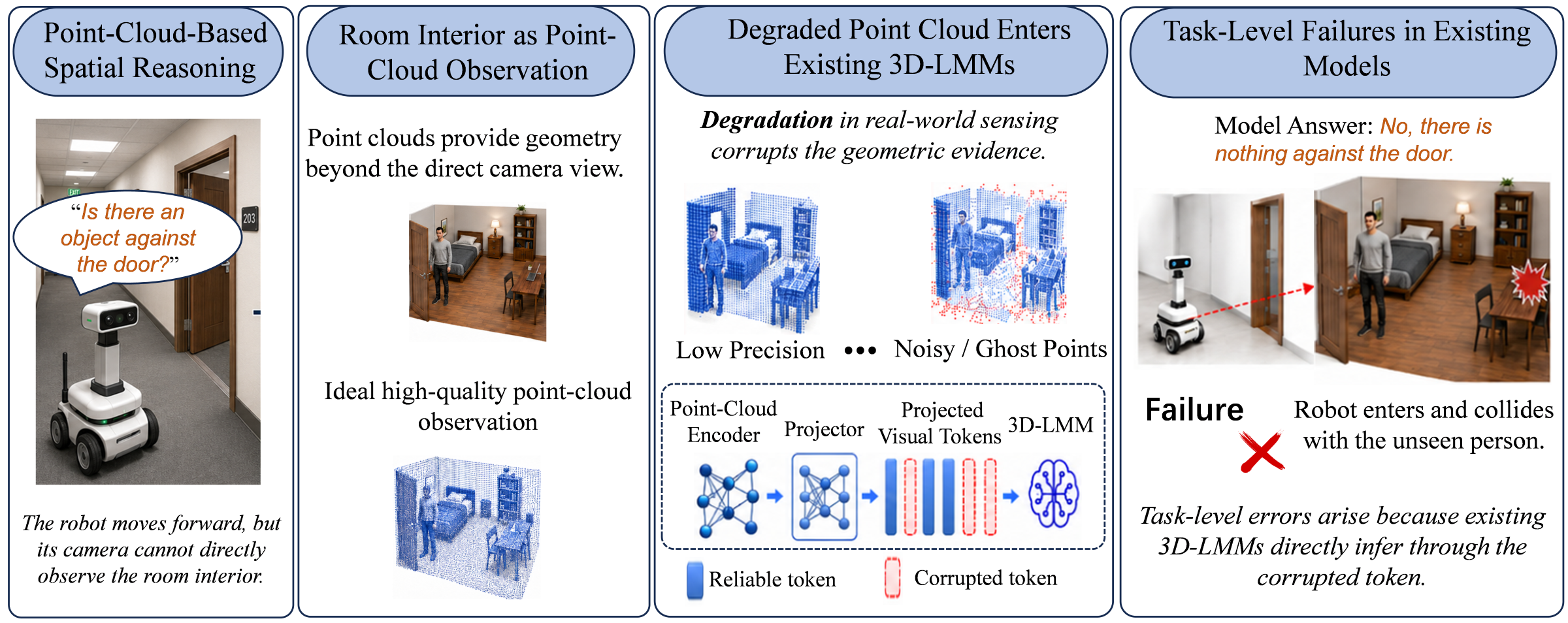}
    \caption{Illustration of degradation-aware 3D spatial reasoning. A frozen 3D-LMM answers a situated 3D question using a degraded point cloud as input. Degradation distorts or removes decoder-facing spatial evidence, leading to answer instability when the model lacks explicit token-space restoration.}
    \label{fig:ch3_task}
\end{figure}

This mismatch matters in real-world deployment. Point clouds acquired by
ranging sensors or RGB-D cameras are affected by sampling limitations and
incomplete observations, as well as sensor-specific
noise~\cite{kitti,nuscenes,radarscenes,pointpillars,centerpoint}. Existing
corruption benchmarks provide controlled robustness
tests~\cite{imagenet_c,modelnet40c,pointcloud_c}, but they mainly evaluate
recognition rather than language-conditioned 3D reasoning. Point-cloud completion can improve raw geometric fidelity~\cite{pointr,snowflakenet}, yet a geometrically improved input does not necessarily produce decoder-aligned tokens after passing through a frozen encoder and projector. Text-based or multi-view alternatives may also discard metric relations or depend on information unavailable in the original point cloud. These limitations leave two unresolved challenges: how to systematically characterize the effects of point-cloud degradation on language-conditioned 3D reasoning, and how to recover the reasoning-relevant representations used by a frozen 3D-LMM when its geometric input is degraded?

To address this gap, we introduce a unified diagnosis-and-restoration
framework comprising SQA3D-C and GeoAnchor. SQA3D-C organizes representative
degradations according to their effects on evidence availability and geometric
fidelity, together with observation reliability. Its paired protocol preserves
the language input and answer target, enabling answer changes and projected-token
drift to be attributed to the degraded 3D observation. By normalizing degraded
performance against clean capability, SQA3D-C further distinguishes genuine
robustness from apparent stability caused by a low clean ceiling. GeoAnchor addresses a structural mismatch between conventional point-cloud
repair and frozen 3D-LMM inference. Specifically, GeoAnchor restores decoder-facing spatial evidence directly. It binds
each visual token to a spatial anchor, uses anchor-defined neighborhoods to
identify geometrically corresponding evidence, and applies gated residual
correction at the projector--decoder interface while keeping the original
3D-LMM frozen.

Our evaluation yields three broader conclusions. First, robust spatial
reasoning depends more on preserving relation-bearing topology than point
quantity: local coordinate distortion can be more destructive than aggressive
sparsification. Second, answer stability is a margin-normalized token
phenomenon, with failures arising when degradation-induced token drift becomes
large relative to the decoder's decision margin; clean accuracy alone is
therefore an unreliable robustness proxy. Third, recovery should target the
evidence actually consumed by the decoder: GeoAnchor restores decoder-facing
relational tokens, whereas the evaluated raw-space completion route fails to
improve upon the frozen degraded baseline. 

Our contributions are summarized as follows:

\begin{itemize}
    \item \textbf{A benchmark for degradation-aware 3D reasoning.}
    We introduce SQA3D-C, a reproducible testbed that evaluates how controlled
    point-cloud degradation affects language-conditioned spatial reasoning.

    \item \textbf{A geometry-anchored restoration mechanism.}
    We propose GeoAnchor, a novel frozen-backbone adapter that restores
    decoder-facing spatial evidence via anchor-guided local correction.

    \item \textbf{A robustness principle for 3D-LMMs.}
    We identify decoder-facing relational evidence, rather than clean accuracy or
    raw geometric fidelity, as the critical representation for degradation
    robustness and reasoning recovery.
\end{itemize}

\section{Related Work}
\label{sec:related_work}

\subsection{3D-LMM Spatial Reasoning and Geometry Reliance}

3D grounding and question-answering methods connect language with
object-level scene evidence~\cite{scanqa,sqa3d}, while recent 3D large
multimodal models (3D-LMMs) project such evidence into language-compatible
visual tokens~\cite{pointllm,threed_llava}. This interface enables frozen language models to reason over 3D scenes, but it also makes spatial prediction dependent on whether the projected tokens preserve the geometry required by the question.

Recent work examines two conditions of this dependence: whether models
actually use geometric evidence and whether that evidence is correctly
aligned. The Point, the Vision
and the Text and Real-3DQA show that models can rely on linguistic shortcuts
despite receiving point-cloud input~\cite{the_point_vision_text,real3dqa}, whereas direction-aware 3D-LMMs reveal failures when scene geometry is
misaligned with the ego-centric question frame~\cite{direction_aware_3dllm}.
Together, these works show that access to 3D input alone does not ensure geometry-grounded reasoning; the relevant spatial evidence must also be preserved and correctly aligned. However, these studies primarily examine clean or curated scenes, not explaining how sensing degradation perturbs the projected representation or when such perturbations change the final spatial answer.

\subsection{Degraded Geometry: Evaluation and Repair}

Real sensing produces imperfect point clouds because acquisition is limited
and observations may be incomplete, with additional errors introduced by the
sensor~\cite{kitti,nuscenes,radarscenes}. Corruption benchmarks convert these
effects into controlled and reproducible evaluation conditions. ImageNet-C
established this paradigm for image recognition~\cite{imagenet_c}, while
ModelNet40-C and PointCloud-C extended it to point-cloud
recognition~\cite{modelnet40c,pointcloud_c}. These benchmarks reveal whether
predicted categories remain stable under corruption, but they cannot test
whether degraded geometry still supports language-conditioned relations or
spatial decisions.

A complementary line of work repairs the point cloud before downstream
inference. PoinTr introduces a geometry-aware Transformer for point-cloud
completion~\cite{pointr}, while AdaPoinTr and GeoFormer further improve
structural recovery~\cite{adapointr,geoformer}. Such methods optimize the
quality of reconstructed geometry in the input domain. For a frozen 3D-LMM,
however, the answer is produced from projected visual tokens rather than
directly from the reconstructed coordinates. Improved raw geometry therefore
does not by itself guarantee that the resulting tokens recover the spatial
evidence expected by the decoder, leaving an unresolved gap between point-space restoration and
reasoning recovery. 

\subsection{3D-to-Language Interfaces and Representation Restoration}

The geometry-to-language interface determines which spatial evidence is
ultimately exposed to the language decoder. Existing 3D-LMMs improve this
interface through cross-modal alignment, redesigned tokenization, or stronger
point-text supervision~\cite{pointllm,minigpt3d,sage,pointllm_r}. These methods
primarily optimize representation alignment during model development, but do
not address how a frozen interface should recover decoder-facing evidence once
the input geometry has been degraded.

Representation-robustness methods offer a related but different strategy.
Feature-denoising networks suppress perturbation-induced variation in
intermediate representations~\cite{xie2019feature}, while Tent adapts a model
at inference time through entropy minimization~\cite{wang2021tent}. These
methods show that internal representations can be corrected without modifying
the raw input. Nevertheless, generic denoising or adaptation does not provide
the spatial correspondence needed to distinguish corrupted relational
evidence from valid geometric variation in a 3D scene.

\section{Token-Space View of Degraded 3D Spatial Reasoning}
\label{sec:geometric_mechanics}

\subsection{Problem Formulation}
\label{subsec:problem_formulation}

\paragraph{Point-text reasoning model.}
Let
$
    \mathcal{P}
    =
    \{(\mathbf{x}_i,\mathbf{a}_i)\}_{i=1}^{N}
$
denote a point cloud, where $\mathbf{x}_i\in\mathbb{R}^{3}$ is the coordinate
of the $i$-th point and $\mathbf{a}_i$ denotes an optional attribute such as
color. Let $q$ denote the textual input, which contains the spatial
situation description and question. A 3D-LMM converts the point cloud into
LLM-compatible visual tokens via 
\begin{equation}
    \mathbf{Z}_{p}
    =
    \phi(\mathcal{P})
    =
    A_p(E_p(\mathcal{P}))
    \in
    \mathbb{R}^{K\times d},
\end{equation}
where $E_p$ and $A_p$ denote the point encoder and projector~\cite{pointllm}, respectively.
Here, $K$ is the number of visual tokens, and $d$ is the token
dimension. The textual input is embedded as
\begin{equation}
    \mathbf{Z}_{q}
    =
    E_t(q)
    \in
    \mathbb{R}^{M\times d}.
\end{equation}
The frozen language decoder then predicts the answer from the concatenated
sequence:
\begin{equation}
    p(y\mid\mathcal{P},q)
    =
    D([\mathbf{Z}_{p};\mathbf{Z}_{q}]).
\end{equation}

The output $y$ is evaluated by exact or relaxed matching~\cite{sqa3d}. Our analysis focuses
on how degradation changes the decoder-facing tokens
$\mathbf{Z}_{p}=\phi(\mathcal{P})$, which provide the geometric evidence used
to answer $q$.

\paragraph{Point-cloud degradation.}
In practical sensing, the model often receives an imperfect point cloud. We
define the degraded input as
\begin{equation}
    \tilde{\mathcal{P}}
    =
    T_{k,s}(\mathcal{P}),
\label{eq:ope}
\end{equation}
where $T_{k,s}$ denotes a degradation operator, while $k$ and $s$ specify its
category and severity. The corresponding operators are defined in the methodology
section.

\paragraph{Intuition.}
Point-cloud degradation perturbs the projected tokens and weakens the spatial
evidence available to the decoder. Geometry-distorting degradations mainly
induce local token drift, whereas partial observation may remove evidence
that cannot be fully recovered. Robust reasoning therefore depends on
whether the remaining token representation still separates competing
answers. 

\subsection{Token-Space Perturbation and Recoverability}
\label{subsec:token_space_recoverability}


\paragraph{Token-space perturbation.}
For each point-cloud input, the frozen 3D encoder and projector produce
decoder-facing visual tokens, while the frozen tokenization process provides
their associated spatial anchors~\cite{threed_llava}. For the clean and degraded inputs, we write
$
    \mathbf{Z}_{\mathrm{clean}}
    =
    \phi(\mathcal{P})$,
    $
    \mathbf{Z}_{\mathrm{deg}}
    =
    \phi(\tilde{\mathcal{P}}),
$
where
$
    \mathbf{Z}_{\mathrm{clean}}
    \in
    \mathbb{R}^{K_{\mathrm{clean}}\times d}, 
    \mathbf{Z}_{\mathrm{deg}}
    \in
    \mathbb{R}^{K_{\mathrm{deg}}\times d}.
$
The corresponding token-associated anchors are
$
    \mathbf{C}_{\mathrm{clean}}
    =
    \rho(\mathcal{P}),
    \qquad
    \mathbf{C}_{\mathrm{deg}}
    =
    \rho(\tilde{\mathcal{P}}),
$
with
$\mathbf{C}_{\mathrm{clean}}
    \in
    \mathbb{R}^{K_{\mathrm{clean}}\times 3}, 
    \mathbf{C}_{\mathrm{deg}}
    \in
\mathbb{R}^{K_{\mathrm{deg}}\times 3}.
$
Here, $\rho(\cdot)$ retrieves the token-associated spatial anchors that arise
as generic by-products of the frozen point-to-token aggregation process.

\paragraph{Anchor-matched clean reference.}
Let $\mathbf{z}_{t,\mathrm{deg}}\in\mathbb{R}^{d}$ and
$\mathbf{c}_{t,\mathrm{deg}}\in\mathbb{R}^{3}$ denote the $t$-th degraded
token and its anchor. Likewise,
$\mathbf{z}_{j,\mathrm{clean}}\in\mathbb{R}^{d}$ and
$\mathbf{c}_{j,\mathrm{clean}}\in\mathbb{R}^{3}$ denote the $j$-th clean
token and anchor. Since $K_{\mathrm{clean}}$ and $K_{\mathrm{deg}}$ may
differ, the two sequences cannot be compared directly by index. For each degraded token
$t\in\{1,\ldots,K_{\mathrm{deg}}\}$, let
$\mathcal{N}_t\subseteq\{1,\ldots,K_{\mathrm{clean}}\}$ contain the indices
of the $r$ clean anchors nearest to $\mathbf{c}_{t,\mathrm{deg}}$. We define
the anchor-matched clean reference as
\begin{equation}
\begin{aligned}
    \bar{\mathbf{z}}_{t,\mathrm{clean}}
    =
    \sum_{j\in\mathcal{N}_t}
    w_{tj}\mathbf{z}_{j,\mathrm{clean}}, 
    \sum_{j\in\mathcal{N}_t}w_{tj}
    =1,
\end{aligned}
\label{eq:anchor_matched_teacher}
\end{equation}
where $w_{tj}\geq 0$ is the distance-softmax interpolation weight
of the $j$-th clean neighbor. Stacking the reference tokens in
degraded-token order gives
$
    \bar{\mathbf{Z}}_{\mathrm{clean}}
    =
    \left[
    \bar{\mathbf{z}}_{1,\mathrm{clean}};
    \ldots;
    \bar{\mathbf{z}}_{K_{\mathrm{deg}},\mathrm{clean}}
    \right]
    \in
    \mathbb{R}^{K_{\mathrm{deg}}\times d}.
$
Thus, anchor matching constructs a clean-token teacher with the degraded
sequence length. The
degradation-induced residual is then well defined as
\begin{equation}
    \boldsymbol{\Delta}
    =
    \mathbf{Z}_{\mathrm{deg}}
    -
    \bar{\mathbf{Z}}_{\mathrm{clean}}.
    \label{eq:token_residual_delta}
\end{equation}

\paragraph{Answer stability.}
Let $F_y(q,\mathbf{Z})$ denote the frozen decoder score for candidate answer
$y$ given question $q$ and visual tokens $\mathbf{Z}$. The prediction under
the anchor-matched reference is
\begin{equation}
    \hat{y}
    =
    \arg\max_{y\in\mathcal{Y}}
    F_y(q,\bar{\mathbf{Z}}_{\mathrm{clean}}),
\end{equation}
where $\mathcal{Y}$ denotes the candidate-answer set. The corresponding
reference margin is
\begin{equation}
\begin{aligned}
    m(q,\bar{\mathbf{Z}}_{\mathrm{clean}})
    =
    F_{\hat{y}}
    (q,\bar{\mathbf{Z}}_{\mathrm{clean}})
    -
    \max_{y\in\mathcal{Y},\,y\neq\hat{y}}
    F_y(q,\bar{\mathbf{Z}}_{\mathrm{clean}}).
\end{aligned}
\label{eq:answer_margin}
\end{equation}
Following Lipschitz margin analysis~\cite{cisse2017parseval,tsuzuku2018lipschitz},
if all candidate scores are locally $L$-Lipschitz, the fixed-set
reference winner is preserved when
\begin{equation}
    2L
    \left\|
    \mathbf{Z}_{\mathrm{deg}}
    -
    \bar{\mathbf{Z}}_{\mathrm{clean}}
    \right\|_F
    <
    m(q,\bar{\mathbf{Z}}_{\mathrm{clean}}).
    \label{eq:stability_condition}
\end{equation}
Eq.~\eqref{eq:stability_condition} defines a sufficient local stability
region: sufficiently small token drift relative to the reference margin
preserves the fixed-set winner, but does not guarantee answer correctness.
Its derivation is provided in the Appendix.

\paragraph{Recoverability.}
GeoAnchor preserves the degraded sequence length
$
    \mathbf{Z}_{\mathrm{corr}}
    =
    H_{\theta}
    (\mathbf{Z}_{\mathrm{deg}},\mathbf{C}_{\mathrm{deg}})
    \in
    \mathbb{R}^{K_{\mathrm{deg}}\times d}.
$
Its corrected residual is
$
    \mathbf{R}_{\theta}
    =
    \mathbf{Z}_{\mathrm{corr}}
    -
    \bar{\mathbf{Z}}_{\mathrm{clean}}.
$
Under the same local decoder assumption, the reference prediction is
preserved if
\begin{equation}
    2L
    \left\|
    \mathbf{R}_{\theta}
    \right\|_F
    <
    m(q,\bar{\mathbf{Z}}_{\mathrm{clean}}).
    \label{eq:recovery_condition}
\end{equation}
GeoAnchor therefore does not need to reconstruct the complete point cloud.
It only needs to reduce the decoder-facing residual sufficiently to restore
prediction consistency under the stated local condition.

\begin{figure}[t]
    \centering
    \includegraphics[width=\columnwidth]{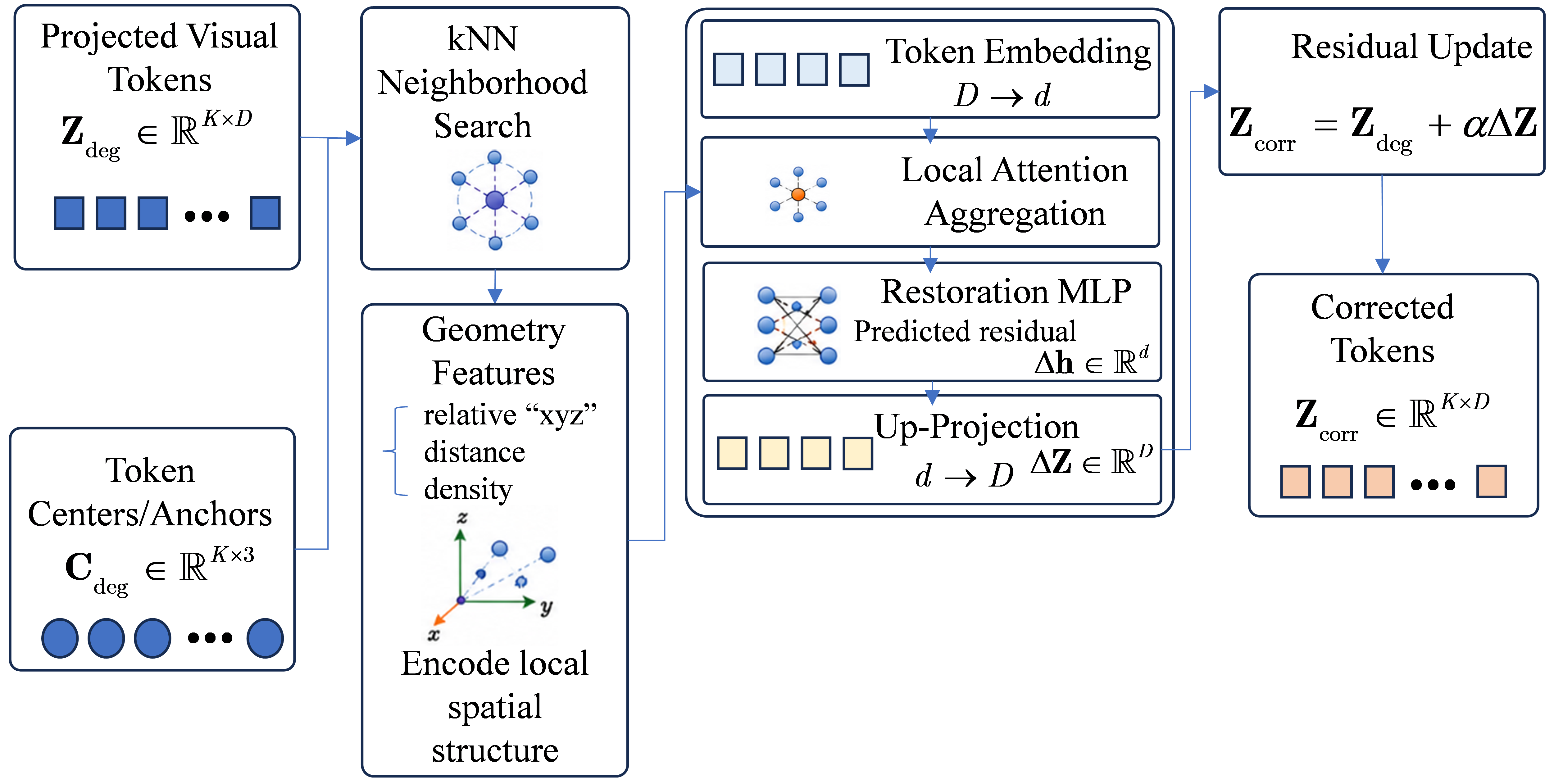}
    \caption{Structure of GeoAnchor adapter.}
    \label{fig:ch3_adapter}
\end{figure}

\begin{figure*}[t]
    \centering
    \includegraphics[width=\textwidth]{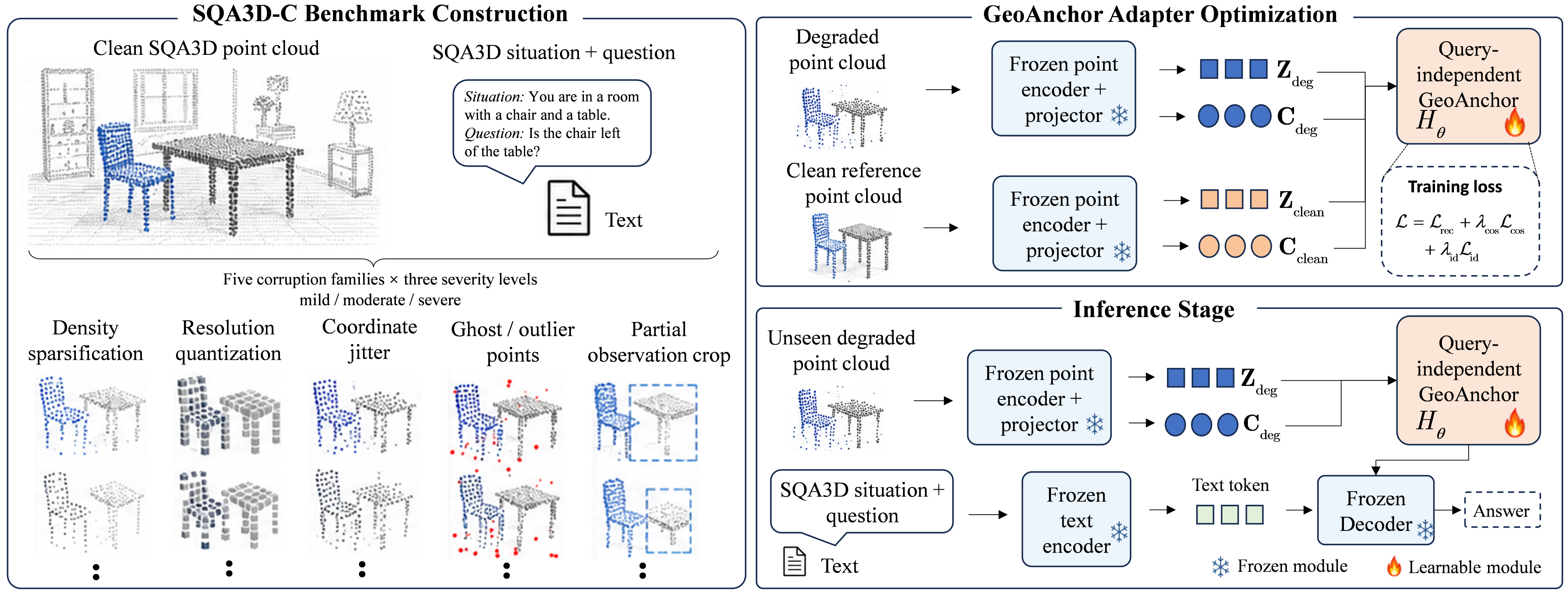}
    \caption{Overview of SQA3D-C and GeoAnchor: SQA3D-C constructs controlled degraded SQA3D point clouds, while GeoAnchor restores degraded point tokens for robust frozen 3D-LMM spatial reasoning.}
    \label{fig:ch3_workflow}
\end{figure*}

\section{Methodology}
\label{sec:methodology}

The preceding token-space analysis motivates the framework in
Fig.~\ref{fig:ch3_workflow}. SQA3D-C constructs paired
clean--degraded inputs under fixed questions and answers,
enabling controlled diagnosis of token drift.
GeoAnchor operates at the decoder-facing token interface:
the frozen encoder/projector produces visual tokens,
then GeoAnchor corrects them, and the frozen decoder generates
the answer.

\subsection{SQA3D-C Benchmark Construction}
\label{subsec:benchmark_construction}

\paragraph{Benchmark construction.}
To characterize how point-cloud degradation affects 3D spatial
reasoning, we construct SQA3D-C by applying controlled
degradation to SQA3D scene point clouds~\cite{sqa3d}.
Following Eq.~\eqref{eq:ope}, each original SQA3D sample $u$
is extended to paired clean--degraded instances:
\begin{equation}
    \mathcal{I}_{u,k,s}
    =
    \left(
    \mathcal{P}_{u},
    \tilde{\mathcal{P}}_{u,k,s},
    q_{u},
    \mathcal{A}_{u},
    \boldsymbol{\mu}_{u,k,s}
    \right),
\end{equation}
where $q_u$ contains the original situation description and
question, $\mathcal{A}_u$ is the annotated answer set, and
$\boldsymbol{\mu}_{u,k,s}$ records the identifiers and
transformation settings required for reproducibility.
By varying only the point-cloud observation while preserving
the language input and evaluation target, SQA3D-C isolates
the effects of degradation on spatial reasoning.
The clean point cloud serves as a paired reference and
is unavailable during degraded inference.

\paragraph{Degradation operators.}
We define five representative operators that abstract common
sensing and observation errors, as shown in Table~\ref{tab:pointcloudc_corruption_parameters}.
These operators provide reproducible models of acquisition
and processing failures without simulating specific sensors,
consistent with prior real-scan and corruption
benchmarks~\cite{uy2019scanobjectnn,wang2023adaptpoint,kong2023robo3d}.

\noindent\textit{(1) Density sparsification.}
To simulate reduced sampling density, we randomly retain
$\lfloor\pi_s N\rfloor$ points without replacement,
where $\pi_s$ denotes the point-retention ratio.

\noindent\textit{(2) Resolution quantization.}
The coordinates are mapped to a spatial grid with spacing $h_s$:
\(T_{\mathrm{res},s}(\mathcal{P})
=
\left\{
\left(
h_s
\left\lfloor
\frac{\mathbf{x}_i}{h_s}
\right\rceil,
\mathbf{a}_i
\right)
\right\}_{i=1}^{N}\),
where $\lfloor\cdot\rceil$ denotes element-wise rounding.

\noindent\textit{(3) Coordinate jitter.}
Independent Gaussian noise is added to each coordinate:
\(T_{\mathrm{jit},s}(\mathcal{P})
=
\left\{
(\mathbf{x}_i+\boldsymbol{\xi}_i,\mathbf{a}_i)
\right\}_{i=1}^{N}\),
where
\(\boldsymbol{\xi}_i
\sim
\mathcal{N}(\mathbf{0},\sigma_s^2\mathbf{I})\),
and $\sigma_s$ controls the perturbation magnitude.

\noindent\textit{(4) Ghost outliers.}
A seeded sampler generates a false-point set $\mathcal{G}_s$
within the scene support:
\(T_{\mathrm{out},s}(\mathcal{P})
=
\mathcal{P}\cup\mathcal{G}_s\),
where
\(|\mathcal{G}_s|=\lfloor\alpha_s N\rfloor\),
and $\alpha_s$ denotes the outlier ratio.

\noindent\textit{(5) Partial observation crop.}
To simulate incomplete spatial coverage, we retain only
points within an axis-aligned crop region centered at a
seeded sampled point. The retained-side ratio controls
the spatial extent of the observation.

\begin{table}[t]
\centering
\scriptsize
\setlength{\tabcolsep}{1mm}
\begin{tabular*}{\columnwidth}{@{\extracolsep{\fill}}lllccc@{}}
\toprule
\multirow{2}{*}{Degradation}
& \multirow{2}{*}{Observation effect}
& \multirow{2}{*}{Parameter}
& \multicolumn{3}{c}{Severity} \\
\cmidrule(lr){4-6}
& & & Mild & Mod. & Sev. \\
\midrule
Density    & Reduced sampling       & Retention ratio & 0.50 & 0.25 & 0.10 \\
Resolution & Discretized geometry   & Grid (m)        & 0.02 & 0.05 & 0.10 \\
Jitter     & Local displacement     & Std. (m)        & 0.01 & 0.03 & 0.05 \\
Ghost      & Spurious observations  & Outlier ratio   & 0.05 & 0.10 & 0.20 \\
Crop       & Missing spatial regions & Side ratio     & 0.80 & 0.60 & 0.40 \\
\bottomrule
\end{tabular*}
\caption{Degradation effects and severity settings.}
\label{tab:pointcloudc_corruption_parameters}
\end{table}

\subsection{Token-Space Adapter Optimization}
\label{subsec:adapter_optimization}

\paragraph{Adapter architecture.}
GeoAnchor realizes the recovery mapping $H_{\theta}$ at the
projector--decoder interface through residual-gated correction:
\begin{equation}
    \mathbf{Z}_{\mathrm{corr}}
    =
    \mathbf{Z}_{\mathrm{deg}}
    +
    \alpha_{\theta}
    G_{\theta}
    (\mathbf{Z}_{\mathrm{deg}},\mathbf{C}_{\mathrm{deg}}),
    \label{eq:residual_adapter}
\end{equation}
where
$
G_{\theta}
(\mathbf{Z}_{\mathrm{deg}},\mathbf{C}_{\mathrm{deg}})
\in
\mathbb{R}^{K_{\mathrm{deg}}\times d}
$
aggregates eight coordinate-nearest tokens and modulates the correction
with a token-wise sigmoid gate, as shown in Fig.~\ref{fig:ch3_adapter}.
The learnable scale $\alpha_{\theta}$ controls the global residual magnitude.
This design preserves the degraded sequence length while limiting unnecessary
changes to reliable token evidence. All parameters of the 3D-LMM
remain frozen.

\paragraph{Anchor-matched clean teacher.}
To supervise the residual correction, we use the paired clean tokens and
anchors defined in the token-space perturbation and recoverability section. Because
$K_{\mathrm{clean}}$ and $K_{\mathrm{deg}}$ may differ, direct index-wise
supervision is invalid. We therefore apply
Eq.~\eqref{eq:anchor_matched_teacher} to match each degraded anchor with nearby
clean anchors, yielding a spatially aligned teacher
$
\bar{\mathbf{Z}}_{\mathrm{clean}}
\in
\mathbb{R}^{K_{\mathrm{deg}}\times d}.
$
The teacher is available only during training, whereas inference requires
only $\mathbf{Z}_{\mathrm{deg}}$ and $\mathbf{C}_{\mathrm{deg}}$.

\paragraph{Optimization objective.}
GeoAnchor is trained with paired clean-token supervision, without answer
labels or auxiliary geometric annotations. The reconstruction term minimizes the squared token-space residual,
while the cosine term aligns token directions:
\begin{equation}
\begin{aligned}
    \mathcal{L}_{\mathrm{rec}}
    &=
    \frac{1}{K_{\mathrm{deg}}}
    \left\|
    \mathbf{Z}_{\mathrm{corr}}
    -
    \bar{\mathbf{Z}}_{\mathrm{clean}}
    \right\|_F^2, \\
    \mathcal{L}_{\mathrm{cos}}
    &=
    \frac{1}{K_{\mathrm{deg}}}
    \sum_{t=1}^{K_{\mathrm{deg}}}
    \left[
    1-
    \operatorname{cos}
    \left(
    \mathbf{z}_{t,\mathrm{corr}},
    \bar{\mathbf{z}}_{t,\mathrm{clean}}
    \right)
    \right],
\end{aligned}
\label{eq:token_alignment_losses}
\end{equation}
where $\operatorname{cos}(\cdot,\cdot)$ denotes cosine similarity.

To preserve reliable clean representations, we regularize the complete adapter
mapping toward the identity function:
\begin{equation}
    \mathcal{L}_{\mathrm{id}}
    =
    \frac{1}{K_{\mathrm{clean}}}
    \left\|
    H_{\theta}
    (\mathbf{Z}_{\mathrm{clean}},\mathbf{C}_{\mathrm{clean}})
    -
    \mathbf{Z}_{\mathrm{clean}}
    \right\|_F^2 .
    \label{eq:identity_loss}
\end{equation}
The overall objective is
\begin{equation}
    \mathcal{L}
    =
    \mathcal{L}_{\mathrm{rec}}
    +
    \lambda_{\mathrm{cos}}
    \mathcal{L}_{\mathrm{cos}}
    +
    \lambda_{\mathrm{id}}
    \mathcal{L}_{\mathrm{id}},
    \label{eq:adapter_objective}
\end{equation}
where $\lambda_{\mathrm{cos}}$ and $\lambda_{\mathrm{id}}$ control directional
alignment and clean-input preservation, respectively.

\textbf{Remark.}
GeoAnchor confines robustness intervention to decoder-facing evidence: an
anchor-matched clean teacher supervises training, while inference uses only
degraded tokens and anchors. By preserving sequence length and leaving the
frozen decoder unchanged, it enables plug-in recovery without question-specific
adaptation or backbone retraining.

\begin{figure*}[t]
    \centering
    \begin{subfigure}[t]{0.32\textwidth}
        \centering
        \includegraphics[width=\linewidth,height=0.18\textheight,keepaspectratio]{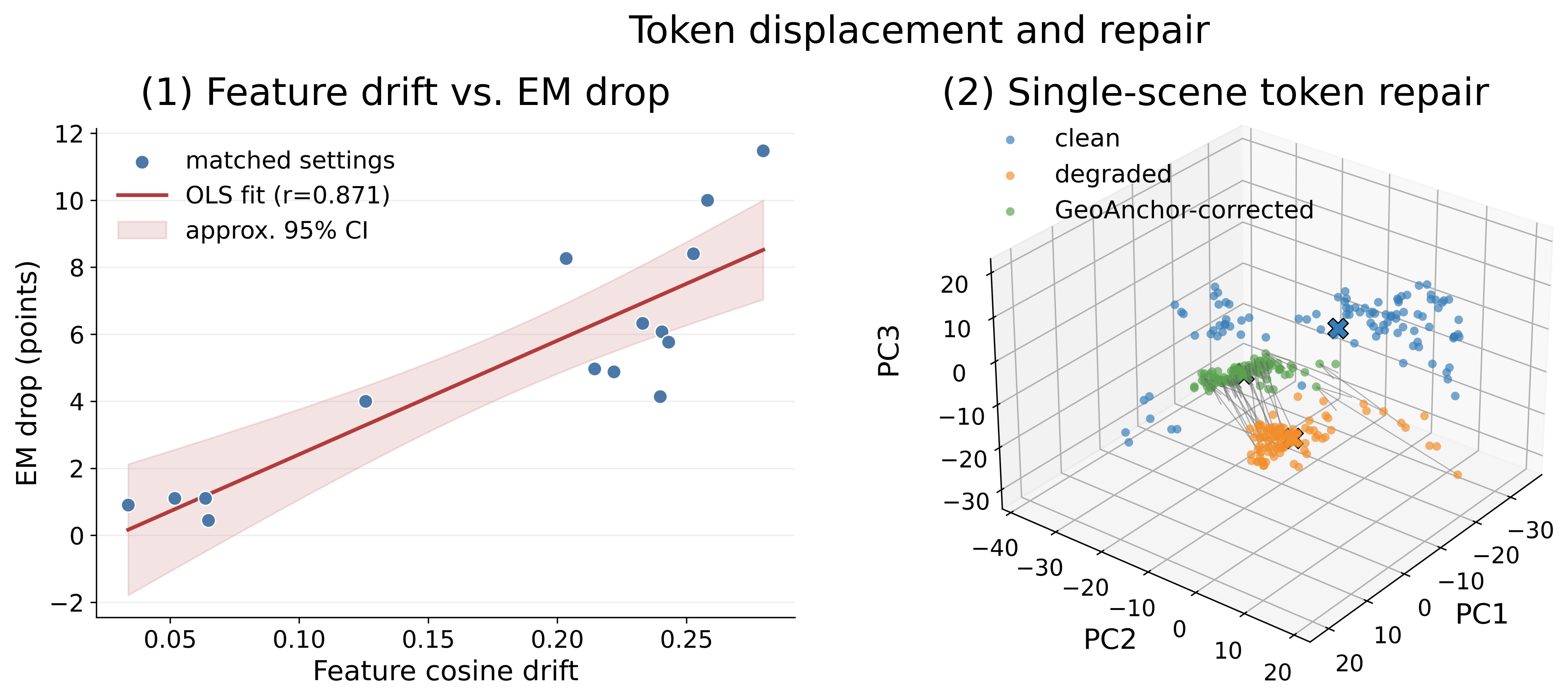}
        \caption{Token drift and repair.}
        \label{fig:val_token_space}
    \end{subfigure}
    \hfill
    \begin{subfigure}[t]{0.32\textwidth}
        \centering
        \includegraphics[width=\linewidth,height=0.18\textheight,keepaspectratio]{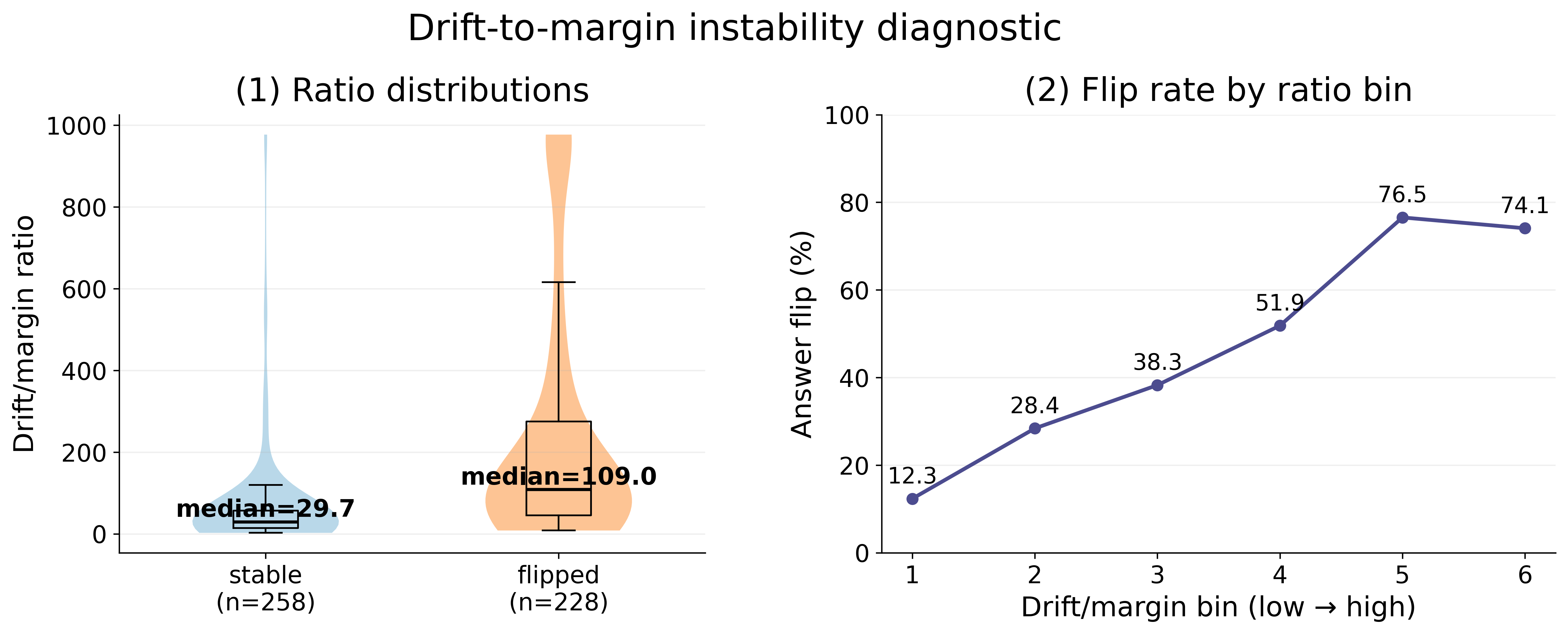}
        \caption{Drift-to-margin instability.}
        \label{fig:val_margin_instability}
    \end{subfigure}
    \hfill
    \begin{subfigure}[t]{0.32\textwidth}
        \centering
        \includegraphics[width=\linewidth,height=0.18\textheight,keepaspectratio]{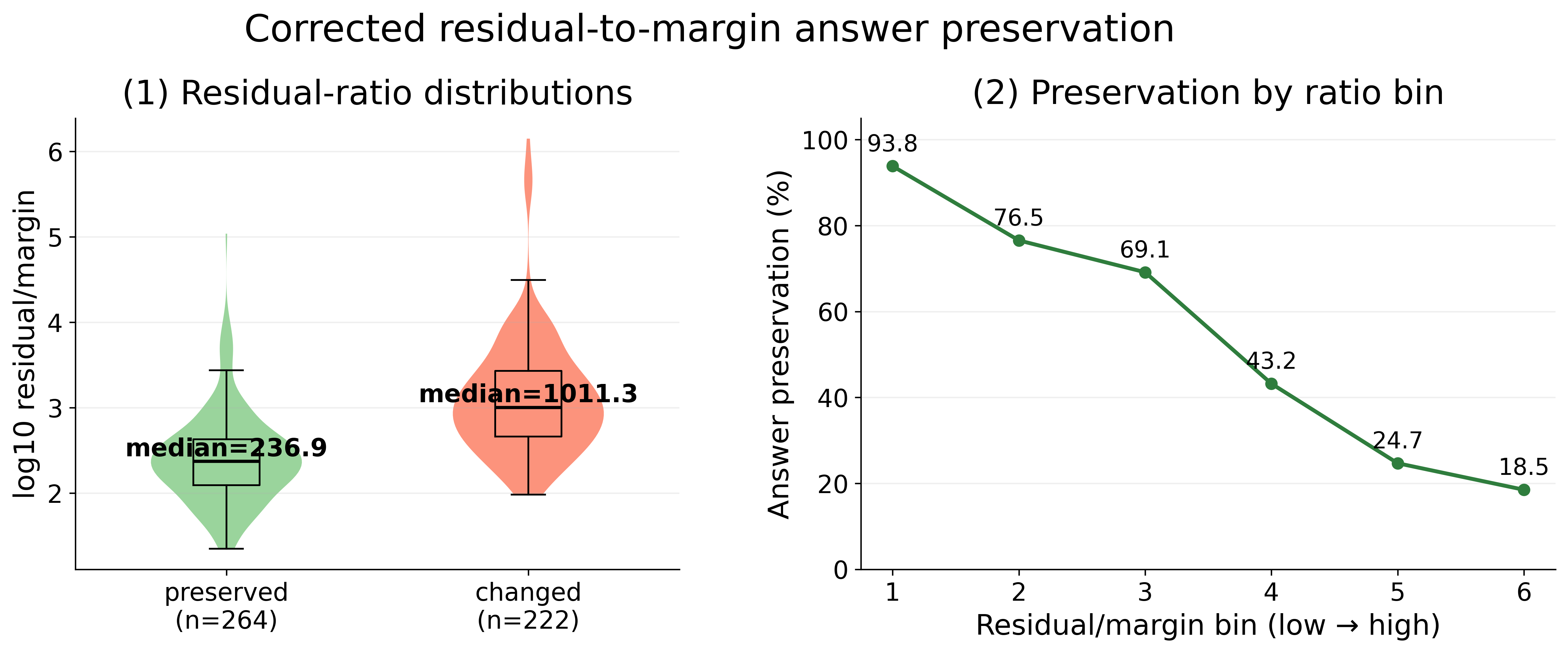}
        \caption{Residual-to-margin preservation.}
        \label{fig:val_recovery_proxy}
    \end{subfigure}
    \caption{
    Token-space validation of SQA3D-C and GeoAnchor. 
    The three panels show token displacement and repair, drift-to-margin answer instability, and residual-to-margin answer preservation.
    }
    \label{fig:token_space_validation}
\end{figure*}

\section{Mechanistic Validation}
\label{sec:validation}

Fig.~\ref{fig:token_space_validation} first examines the representation-level
quantities defined in our analysis. Point-cloud degradation displaces
decoder-facing tokens from their anchor-matched clean references, producing
the residual $\boldsymbol{\Delta}$ in
Eq.~\eqref{eq:token_residual_delta}. GeoAnchor reduces this displacement,
yielding a smaller corrected residual $\mathbf{R}_{\theta}$ as defined in
Eq.~\eqref{eq:recovery_condition}.

Then, according to Eq.~\eqref{eq:stability_condition}, prediction stability depends
on the magnitude of the induced residual relative to the reference decision
margin. Because the local Lipschitz constant $L$ is unknown, we evaluate
$
\|\boldsymbol{\Delta}\|_F/
m(q,\bar{\mathbf{Z}}_{\mathrm{clean}})
$
and
$
\|\mathbf{R}_{\theta}\|_F/
m(q,\bar{\mathbf{Z}}_{\mathrm{clean}})
$
as empirical instability and preservation proxies, respectively.
Fig.~\ref{fig:token_space_validation} shows that answer flips concentrate
when degradation-induced drift is large relative to the margin, whereas answer
preservation becomes more likely after GeoAnchor reduces this relative
residual. These results support the proposed mechanism: degradation perturbs
decoder-facing evidence, but its effect on answer stability is governed
by the resulting token drift relative to the decoder's available
decision tolerance, not by drift magnitude alone.
Detailed statistics are provided in the Appendix.



\begin{table*}[t]
\centering
\scriptsize
\setlength{\tabcolsep}{1mm}
\begin{tabular*}{\textwidth}{@{\extracolsep{\fill}}llrrrrrrrrrrrrrr@{}}
\toprule
\multirow{2}{*}{Input Condition} & \multirow{2}{*}{Severity}
& \multicolumn{2}{c}{Overall}
& \multicolumn{6}{c}{Question Form}
& \multicolumn{6}{c}{Function Type} \\
\cmidrule(lr){3-4}
\cmidrule(lr){5-10}
\cmidrule(lr){11-16}
& & Baseline & GeoAnchor
& What & Is & How & Can & Which & Q-Other
& Yes/No & Obj-Spatial & Attribute & Counting & Ego-Spatial & F-Other \\
\midrule
Clean & -- & 55.19 & 55.50 & 46.12 & 69.35 & 49.03 & 71.93 & 49.57 & 45.31 & 71.52 & 37.80 & 60.44 & 51.80 & 51.34 & 51.70 \\
\midrule
\multirow{3}{*}{Density}
& Mild & 54.28 & 54.70 & 44.20 & 69.02 & 49.68 & 71.93 & 48.15 & 43.75 & 70.43 & 37.20 & 59.18 & 52.36 & 50.19 & 50.46 \\
& Mod.  & 54.73 & 54.95 & 44.55 & 68.90 & 49.89 & 70.76 & 50.71 & 45.94 & 69.78 & 36.59 & 59.50 & 52.17 & 50.77 & 51.78 \\
& Sev.  & 51.18 & 52.78 & 39.93 & 65.32 & 46.67 & 68.42 & 48.43 & 43.12 & 65.43 & 34.15 & 56.99 & 49.15 & 45.59 & 48.30 \\
\midrule
\multirow{3}{*}{Resolution}
& Mild & 54.08 & 54.48 & 43.16 & 69.24 & 50.75 & 70.18 & 49.00 & 44.06 & 70.00 & 35.37 & 60.60 & 53.31 & 48.66 & 49.79 \\
& Mod.  & 50.30 & 51.95 & 38.19 & 65.32 & 43.23 & 70.76 & 47.86 & 42.81 & 66.96 & 31.71 & 56.83 & 45.75 & 44.44 & 47.56 \\
& Sev.  & 46.92 & 49.52 & 35.40 & 61.41 & 36.56 & 68.13 & 47.29 & 39.69 & 59.35 & 30.49 & 54.32 & 39.32 & 41.57 & 46.15 \\
\midrule
\multirow{3}{*}{Jitter}
& Mild & 54.08 & 54.70 & 45.07 & 67.90 & 49.89 & 69.59 & 49.29 & 42.50 & 68.70 & 34.76 & 59.03 & 52.93 & 49.81 & 50.87 \\
& Mod.  & 45.18 & 47.57 & 35.66 & 58.39 & 30.97 & 67.25 & 47.29 & 37.19 & 58.48 & 31.71 & 52.90 & 33.27 & 42.15 & 44.41 \\
& Sev.  & 43.71 & 46.99 & 34.26 & 56.94 & 26.45 & 66.96 & 47.29 & 36.88 & 55.43 & 28.66 & 52.12 & 29.68 & 40.23 & 44.49 \\
\midrule
\multirow{3}{*}{Ghost}
& Mild & 51.04 & 51.52 & 39.93 & 66.11 & 43.44 & 70.47 & 49.29 & 40.94 & 68.04 & 35.37 & 57.30 & 46.31 & 45.02 & 48.05 \\
& Mod.  & 49.42 & 50.67 & 37.75 & 64.21 & 40.65 & 70.76 & 47.01 & 42.50 & 66.52 & 31.10 & 55.73 & 43.29 & 43.87 & 47.14 \\
& Sev.  & 49.10 & 49.76 & 37.49 & 64.21 & 38.92 & 70.47 & 47.86 & 41.88 & 65.87 & 31.71 & 56.20 & 41.40 & 42.72 & 47.47 \\
\midrule
\multirow{3}{*}{Crop}
& Mild & 50.21 & 50.55 & 39.58 & 64.32 & 39.78 & 69.01 & 51.00 & 43.12 & 64.35 & 31.71 & 56.51 & 42.72 & 44.64 & 49.71 \\
& Mod.  & 48.85 & 48.92 & 37.93 & 63.98 & 36.99 & 69.30 & 47.29 & 42.81 & 64.57 & 31.10 & 54.47 & 40.45 & 43.30 & 48.38 \\
& Sev.  & 46.77 & 47.76 & 37.14 & 59.96 & 31.83 & 66.67 & 48.72 & 42.81 & 62.39 & 25.61 & 52.28 & 36.29 & 42.15 & 47.39 \\
\bottomrule
\end{tabular*}
\caption{SQA3D-C setting-wise EM on the official SQA3D test split. Overall columns compare frozen 3D-LLaVA and GeoAnchor, while type-wise columns report frozen-baseline EM only.}
\label{tab:setting_typewise_base_em_only_types}
\end{table*}

\begin{table}[t]
\centering
\scriptsize
\setlength{\tabcolsep}{1mm}
\begin{tabular*}{\columnwidth}{@{\extracolsep{\fill}}lcccc@{}}
\toprule
Model & Clean & PB & R-PCRS & B-PCRS \\
\midrule
3D-LLaVA
& \textbf{55.19}/\textbf{57.89}
& 49.99/52.40
& 90.58/90.52
& 90.58/90.52 \\
Chat-Scene
& 54.62/57.43
& \textbf{54.40}/\textbf{57.21}
& \textbf{99.60}/99.62
& \textbf{98.57}/\textbf{98.83} \\
LL3DA
& 30.75/32.31
& 30.33/32.21
& 98.64/\textbf{99.68}
& 54.96/55.64 \\
\bottomrule
\end{tabular*}
\caption{Cross-model robustness on SQA3D-C. PB averages the 15 degraded settings, while R-PCRS and B-PCRS measure route-specific and clean-reference-normalized retention.}
\label{tab:pcrs_balanced_summary}
\end{table}

\begin{table}[t]
\centering
\scriptsize
\setlength{\tabcolsep}{1mm}
\begin{tabular*}{\columnwidth}{@{\extracolsep{\fill}}lccccc@{}}
\toprule
Route & Input & Setting & EM/EM-R & R-PCRS & B-PCRS \\
\midrule
3D-LLaVA 
& P & Clean 
& 55.19/57.89 
& -- 
& -- \\
3D-LLaVA 
& P & Mean-15 
& 49.99/52.40 
& 90.58/90.52 
& 90.58/90.52 \\
GeoAnchor 
& P & Mean-15 
& \textbf{51.12}/\textbf{53.63} 
& 92.11/92.29
& 92.63/92.64 \\
GeoFormer + 3D-LLaVA 
& P & Mean-15 
& 45.01/47.15 
& 81.55/81.45 
& 81.55/81.45 \\
InternVL3 
& I & Clean 
& 43.31/46.43 
& -- 
& -- \\
InternVL3 
& I & Mean-15 
& 42.19/45.53 
& 97.41/98.06 
& 76.45/78.65 \\
Qwen 
& T & Clean 
& 39.41/43.76 
& -- 
& -- \\
\bottomrule
\end{tabular*}
\caption{Alternative routes for degraded 3D observations. Mean-15 averages the 15 SQA3D-C settings, and P/I/T denote point-cloud, image, and text inputs.}
\label{tab:alternative_route_diagnostics}
\end{table}

\begin{figure}[t]
    \centering
    \includegraphics[width=0.98\columnwidth]{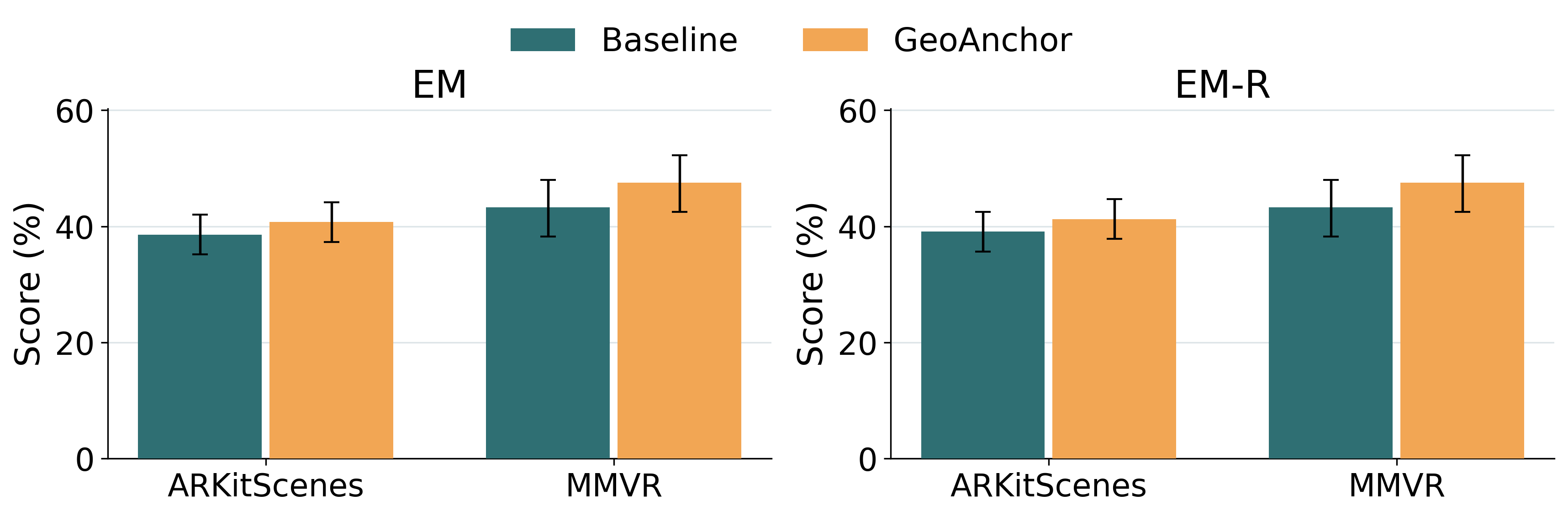}
    \caption{Overall real-domain performance.}
    \label{fig:realdomain_overall_bootstrap}
\end{figure}

\begin{figure}[t]
    \centering
    \includegraphics[width=0.98\columnwidth]{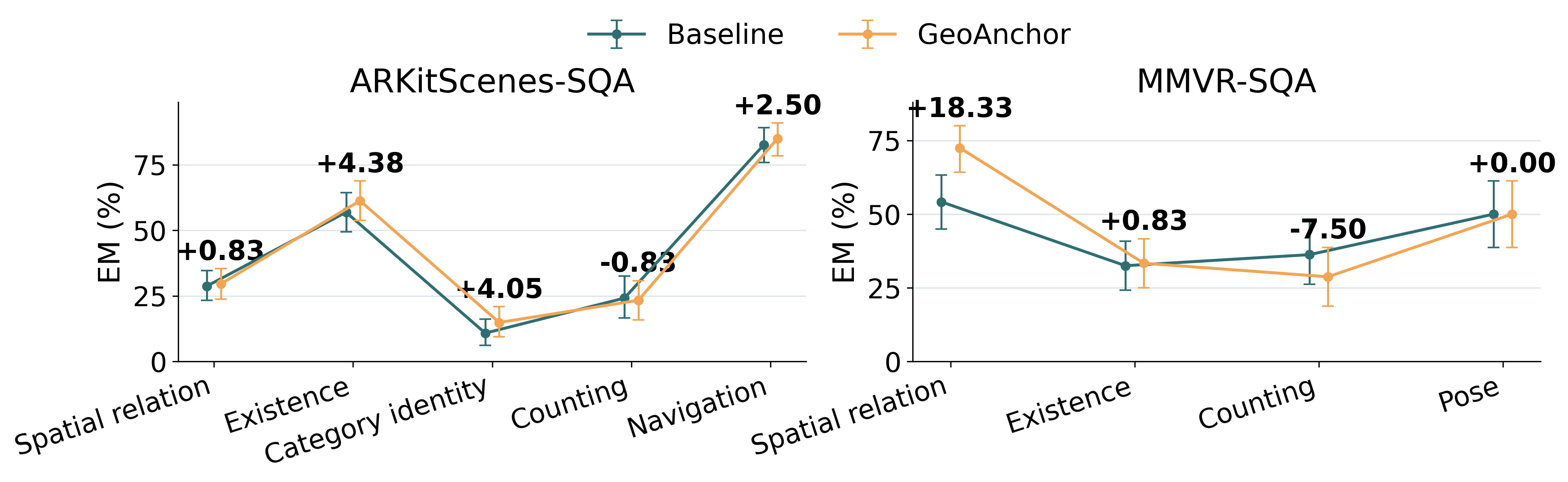}
    \caption{Type-wise real-domain EM.}
    \label{fig:realdomain_family_bootstrap}
\end{figure}

\begin{table}[t]
\centering
\scriptsize
\setlength{\tabcolsep}{1mm}
\begin{tabular*}{\columnwidth}{@{\extracolsep{\fill}}lcccc@{}}
\toprule
Variant & Clean & Mean Deg. & Gain & Clean $\Delta$ \\
\midrule
Baseline 
& 55.19/57.89 
& 49.99/52.40 
& -- 
& -- \\
w/o local agg. 
& 55.24/57.93 
& 50.48/52.98 
& +0.49/+0.58 
& +0.05/+0.04 \\
w/o cosine loss 
& 55.39/57.98 
& 50.79/53.26 
& +0.80/+0.86 
& +0.20/+0.09 \\
w/o identity loss 
& 54.88/57.35 
& 50.91/53.38 
& +0.92/+0.98 
& -0.31/-0.54 \\
GeoAnchor (5.85M params)
& \textbf{55.50/58.11} 
& \textbf{51.12/53.63} 
& \textbf{+1.13/+1.24} 
& \textbf{+0.31/+0.22} \\
\bottomrule
\end{tabular*}
\caption{GeoAnchor ablation on SQA3D-C. Mean Deg. averages the 15 degraded settings, and gains are measured against the frozen degraded baseline.}
\label{tab:geoanchor_ablation}
\end{table}

\section{Performance Evaluation}
\label{sec:performance}

\subsection{Experimental Setup}
\label{subsec:experimental_setup}

\paragraph{Benchmark protocol.}
SQA3D-C follows the official SQA3D data splits~\cite{sqa3d} and evaluates
robustness through paired clean--degraded counterfactuals (Here, ``clean'' denotes the original ScanNet reconstruction, not noise-free
geometry). For each QA sample,
we keep the situation description, question, and answer annotations unchanged,
and perturb only the scene point cloud. The official test split therefore
yields 15 matched degradation settings for every QA instance, covering five
corruption families and three severities. This paired design isolates 3D
evidence degradation from language-context or answer-distribution changes,
allowing answer flips and token drift to be attributed to the corrupted point
cloud. We report exact match (EM) and relaxed exact match (EM-R), with
setting-wise, type-wise, and route-wise analyses used to separate overall
accuracy, functional vulnerability, and degradation robustness.

\paragraph{Robustness metrics.}
For route $r$ and metric
$\mu\in\{\mathrm{EM},\mathrm{EM\mbox{-}R}\}$, we define
mean degraded performance (PB) as
$\mathrm{PB}_{r}^{\mu}
=\frac{1}{15}\sum_{(k,s)}P_{r,k,s}^{\mu}$,
where $P_{r,k,s}^{\mu}$ denotes performance under corruption family $k$ and
severity $s$. PB is equivalent to Mean-15 and follows the common-corruption
evaluation protocol~\cite{wang2023adaptpoint,kong2023robo3d}. To distinguish
different notions of robustness, we report both route-specific retention and
clean-reference-normalized degraded capability:
$\mathrm{R\mbox{-}PCRS}_{r}^{\mu}
=100\,\mathrm{PB}_{r}^{\mu}/P_{r,\mathrm{clean}}^{\mu}$
and
$\mathrm{B\mbox{-}PCRS}_{r}^{\mu}
=100\,\mathrm{PB}_{r}^{\mu}/P_{\mathrm{ref},\mathrm{clean}}^{\mu}$.
Here, the shared reference is the clean frozen 3D-LLaVA score.
R-PCRS (PCRS denotes point-cloud robustness score) measures retention relative to a route's own clean performance,
whereas B-PCRS measures degraded capability against the shared reference,
avoiding inflated retention scores from low clean ceilings.

\paragraph{Models and comparison routes.}
Our main testbed is frozen 3D-LLaVA-7B~\cite{threed_llava}, the state-of-the-art point-text spatial reasoning model. To evaluate whether SQA3D-C reveals model-dependent robustness, we further include two widely recognized models Chat-Scene~\cite{chat_scene}
and LL3DA~\cite{ll3da}. To test whether degraded observations can be handled
by alternative routes, we compare GeoFormer + 3D-LLaVA~\cite{geoformer} as a
raw-space completion route with InternVL3-8B~\cite{internvl3} and
Qwen-7B-Instruct~\cite{qwen} as image- and text-mediated routes. In
Table~\ref{tab:alternative_route_diagnostics}, P, I, and T denote point-cloud,
image, and text inputs, respectively.

We evaluate zero-shot transfer without dataset-specific tuning on
ARKitScenes-SQA (40 test scenes, 788 QA), derived from mobile RGB-D
reconstruction~\cite{baruch2021arkitscenes}, and MMVR-SQA
(40 test contexts, 400 QA), derived from multi-view indoor radar
data~\cite{rahman2024mmvr}. These datasets assess token-space
restoration under real sensing conditions.

\subsection{Degradation Sensitivity and Recovery}
\label{subsec:pointcloudc_recovery}

Table~\ref{tab:setting_typewise_base_em_only_types} shows that
spatial-reasoning robustness depends more on preserving relation-bearing
geometry than on point quantity. Coordinate jitter is more destructive than
aggressive sparsification despite retaining all observed points, while reasoning about spatial relations is more vulnerable to
geometric degradation than recognizing object attributes.

GeoAnchor recovers 21.7\% of the EM loss and 22.4\% of the EM-R loss while
preserving clean performance. Its gains concentrate on jitter and
quantization, where spatial evidence is displaced rather than removed, whereas
partial observation remains less recoverable. This contrast identifies the
method's operating principle: decoder-facing restoration can repair corrupted
relational evidence, but cannot replace evidence that is no longer observed.

\subsection{Cross-Model and Route Diagnostics}
\label{subsec:cross_model_diagnostics}

Table~\ref{tab:pcrs_balanced_summary} separates clean capability from
degradation robustness. Chat-Scene slightly trails 3D-LLaVA on clean inputs
but achieves higher degraded performance, whereas LL3DA combines high
route-specific retention with substantially lower clean-reference-normalized
retention. These contrasts show that self-normalized retention can overstate
robustness when the clean ceiling is low; genuine robustness requires both
prediction stability and competitive degraded capability.

Table~\ref{tab:alternative_route_diagnostics} further distinguishes recovery
space from input modality. GeoAnchor improves the frozen point-cloud baseline,
whereas the evaluated GeoFormer completion route reduces degraded performance.
InternVL3 preserves most of its own clean capability but remains below the
point-cloud-native route in absolute performance. Thus, neither raw-space
reconstruction nor high within-route retention guarantees reasoning recovery;
the more direct intervention target is the decoder-facing evidence used for
prediction.

\subsection{Zero-Shot Transfer and Boundary Cases}
\label{subsec:realdomain_transfer}

Without dataset-specific tuning, GeoAnchor yields relative EM improvements of
5.5\% on ARKitScenes-SQA and 9.6\% on MMVR-SQA, as shown in
Fig.~\ref{fig:realdomain_overall_bootstrap}. The type-wise results in
Fig.~\ref{fig:realdomain_family_bootstrap} show that gains concentrate on
grounding-related functions for ARKitScenes-SQA and on spatial relations for
MMVR-SQA. This cross-domain transfer suggests that geometry-anchored token
restoration generalizes beyond the synthetic corruptions of SQA3D-C.

\subsection{Ablation Study}
\label{subsec:design_analysis}

Table~\ref{tab:geoanchor_ablation} confirms that anchor-defined local
aggregation is the core restoration mechanism, as removing it causes the
largest loss in degraded performance. Cosine alignment strengthens token
recovery, whereas identity regularization preserves clean behavior, enabling
GeoAnchor to improve robustness without trading off clean capability.

\paragraph{Limitations.}
GeoAnchor does not consistently improve counting on the two real-domain
datasets, suggesting that anchor-based local aggregation may restore
relational coherence without preserving instance separability. GeoAnchor cannot reliably recover deleted instances or cardinality cues
from surviving evidence alone, motivating missing-evidence-aware restoration.

\section{Conclusion}

We introduced SQA3D-C to expose how point-cloud degradation propagates from
relational geometry to decoder-facing token drift and answer failure. We
further proposed GeoAnchor to restore this evidence without modifying the
frozen 3D-LMM. Our findings show that local coordinate fidelity can matter more
than point density, suggesting that future mobile-device and radar-based
spatial reasoning systems should prioritize geometric accuracy rather than
treating denser point clouds as sufficient. More broadly, robustness should be
evaluated and improved at the decoder-facing representation actually used for
decision making.

\section*{Acknowledgments}

This work was supported in part by the Guangdong Science and Technology Program under Grant 2024B0101030002;
in part by the Basic Research Project of the Hetao Shenzhen-Hong Kong (HK) Science and Technology Cooperation Zone under Grant HZQBKCZYZ-2021067;
in part by the Shenzhen Outstanding Talents Training Fund under Grant 202002;
in part by the National Natural Science Foundation of China (NSFC) under Grants 62293482, U25A20390, 62471424, and 62572329;
in part by the Guangdong Research Projects under Grants 2017ZT07X152 and 2019CX01X104;
in part by the Guangdong Provincial Key Laboratory of Future Networks of Intelligence under Grant 2022B1212010001;
in part by the Shenzhen Key Laboratory of Big Data and Artificial Intelligence under Grant SYSPG20241211173853027;
in part by the Guangdong Province Radio Science Data Center under Grant 2025B1212070001;
in part by the National Key Research and Development Program of China under Grant 2018YFB1800800;
in part by the Shenzhen Fundamental Research Program under Grant JCYJ20250604141209012;
in part by the Guangdong Basic and Applied Basic Research Foundation under Grants 2025A1515011557 and 2026A1515050003;
and in part by the Shenzhen Science and Technology Program under Grant JCYJ20240813142301003.

\bibliography{body/aaai2027}


%% file: appendix/macros.tex
\newcommand{\Zclean}{\bar{\mathbf{Z}}_{\mathrm{clean}}}
\newcommand{\Zdeg}{\mathbf{Z}_{\mathrm{deg}}}
\newcommand{\Zcorr}{\mathbf{Z}_{\mathrm{corr}}}
\newcommand{\Cdeg}{\mathbf{C}_{\mathrm{deg}}}
\newcommand{\EM}{\mathrm{EM}}
\newcommand{\EMR}{\mathrm{EM\text{-}R}}

%% file: appendix/V4.tex
\maketitle

\tableofcontents
\newpage

\appendix

\section{Theoretical Derivations}
\label{app:theory_metrics}

We formalize the relation between decoder-facing token drift and answer
stability. Specifically, we derive a sufficient condition showing that the
prediction induced by an anchor-matched clean reference is preserved when the
token residual remains small relative to the frozen decoder's local decision
margin. This result motivates GeoAnchor to reduce corrected token residuals
rather than reconstruct the raw clean point cloud, while guaranteeing only
reference-prediction consistency rather than ground-truth correctness.

\subsection{Proof for Token-Space Perturbation and Recoverability}
\label{app:token_stability}

Let $F_y(q,\mathbf{Z})$ denote the score assigned by the frozen decoder to a
candidate answer $y$, where $q$ is the textual input and $\mathbf{Z}$ denotes
the decoder-facing visual tokens. Let $\mathcal{Y}$ be the candidate-answer set
used for score comparison. For each degraded input, clean and degraded token sequences may not be
row-aligned. We therefore use anchor matching to resample the clean-token
teacher to the degraded sequence length:
\begin{equation}
    \mathbf{Z}_{\mathrm{ref}}
    \triangleq
    \bar{\mathbf{Z}}_{\mathrm{clean}}
    \in
    \mathbb{R}^{K_{\mathrm{deg}}\times d}.
    \label{eq:app_reference_tokens}
\end{equation}
This makes token-space comparison well defined even when
$K_{\mathrm{clean}}\neq K_{\mathrm{deg}}$. Under the anchor-matched reference, the frozen decoder predicts
\begin{equation}
    \hat{y}
    =
    \arg\max_{y\in\mathcal{Y}}
    F_y(q,\mathbf{Z}_{\mathrm{ref}}).
    \label{eq:app_reference_prediction}
\end{equation}
The corresponding reference margin is defined as
\begin{equation}
    m(q,\mathbf{Z}_{\mathrm{ref}})
    =
    F_{\hat{y}}(q,\mathbf{Z}_{\mathrm{ref}})
    -
    \max_{y\in\mathcal{Y},\,y\neq\hat{y}}
    F_y(q,\mathbf{Z}_{\mathrm{ref}}).
    \label{eq:app_answer_margin}
\end{equation}
This margin measures how much the reference prediction $\hat{y}$ exceeds the
strongest competing answer under the reference token sequence.

For a fixed question $q$, each candidate score $F_y(q,\mathbf{Z})$ can be viewed
as a scalar function of the visual tokens. We assume that, in a local
neighborhood of $\mathbf{Z}_{\mathrm{ref}}$, every candidate score is
$L$-Lipschitz (reference is in the manuscript):
\begin{equation}
    \left|
    F_y(q,\mathbf{Z})
    -
    F_y(q,\mathbf{Z}_{\mathrm{ref}})
    \right|
    \leq
    L
    \left\|
    \mathbf{Z}
    -
    \mathbf{Z}_{\mathrm{ref}}
    \right\|_F ,
    \qquad
    \forall y\in\mathcal{Y}.
    \label{eq:app_lipschitz_assumption}
\end{equation}
Thus, if the visual tokens move by
$\|\mathbf{Z}-\mathbf{Z}_{\mathrm{ref}}\|_F$, the score of each candidate answer
can change by at most $L\|\mathbf{Z}-\mathbf{Z}_{\mathrm{ref}}\|_F$. For any competing answer $y\neq\hat{y}$, define the score gap
\begin{equation}
    \Delta_y(q,\mathbf{Z})
    =
    F_{\hat{y}}(q,\mathbf{Z})
    -
    F_y(q,\mathbf{Z}).
    \label{eq:app_score_gap}
\end{equation}
We decompose this gap around the reference token sequence as
\begin{equation}
\begin{aligned}
    \Delta_y(q,\mathbf{Z})
    &=
    F_{\hat{y}}(q,\mathbf{Z})
    -
    F_y(q,\mathbf{Z})
    \\
    &=
    F_{\hat{y}}(q,\mathbf{Z}_{\mathrm{ref}})
    -
    F_y(q,\mathbf{Z}_{\mathrm{ref}})
    \\
    &\quad+
    \left[
    F_{\hat{y}}(q,\mathbf{Z})
    -
    F_{\hat{y}}(q,\mathbf{Z}_{\mathrm{ref}})
    \right]
    \\
    &\quad-
    \left[
    F_y(q,\mathbf{Z})
    -
    F_y(q,\mathbf{Z}_{\mathrm{ref}})
    \right].
\end{aligned}
    \label{eq:app_gap_decomposition}
\end{equation}
The second term is the score perturbation of the reference prediction
$\hat{y}$, while the third term is the score perturbation of the competing
answer $y$. By the Lipschitz assumption,
\begin{equation}
    F_{\hat{y}}(q,\mathbf{Z})
    -
    F_{\hat{y}}(q,\mathbf{Z}_{\mathrm{ref}})
    \geq
    -
    L
    \left\|
    \mathbf{Z}
    -
    \mathbf{Z}_{\mathrm{ref}}
    \right\|_F ,
    \label{eq:app_preferred_lower}
\end{equation}
and
\begin{equation}
    F_y(q,\mathbf{Z})
    -
    F_y(q,\mathbf{Z}_{\mathrm{ref}})
    \leq
    L
    \left\|
    \mathbf{Z}
    -
    \mathbf{Z}_{\mathrm{ref}}
    \right\|_F .
    \label{eq:app_competing_upper}
\end{equation}
Therefore, the preferred answer can lose at most
$L\|\mathbf{Z}-\mathbf{Z}_{\mathrm{ref}}\|_F$ score, while a competing answer
can gain at most the same amount. Substituting
Eqs.~\eqref{eq:app_preferred_lower} and~\eqref{eq:app_competing_upper} into
Eq.~\eqref{eq:app_gap_decomposition} gives
\begin{equation}
\begin{aligned}
    \Delta_y(q,\mathbf{Z})
    &\geq
    \Delta_y(q,\mathbf{Z}_{\mathrm{ref}})
    -
    2L
    \left\|
    \mathbf{Z}
    -
    \mathbf{Z}_{\mathrm{ref}}
    \right\|_F                                      \\
    &\geq
    m(q,\mathbf{Z}_{\mathrm{ref}})
    -
    2L
    \left\|
    \mathbf{Z}
    -
    \mathbf{Z}_{\mathrm{ref}}
    \right\|_F .
\end{aligned}
    \label{eq:app_margin_lower_bound}
\end{equation}
The second inequality follows from the definition of the reference margin,
because $\Delta_y(q,\mathbf{Z}_{\mathrm{ref}})$ is at least
$m(q,\mathbf{Z}_{\mathrm{ref}})$ for every competing answer
$y\neq\hat{y}$.

Therefore, if
\begin{equation}
    2L
    \left\|
    \mathbf{Z}
    -
    \mathbf{Z}_{\mathrm{ref}}
    \right\|_F
    <
    m(q,\mathbf{Z}_{\mathrm{ref}}),
    \label{eq:app_stability_condition}
\end{equation}
then $\Delta_y(q,\mathbf{Z})>0$ for all $y\neq\hat{y}$. Hence the frozen
decoder still prefers $\hat{y}$ under $\mathbf{Z}$:
\begin{equation}
    \arg\max_{y\in\mathcal{Y}}F_y(q,\mathbf{Z})
    =
    \hat{y}
    =
    \arg\max_{y\in\mathcal{Y}}F_y(q,\mathbf{Z}_{\mathrm{ref}}).
    \label{eq:app_prediction_preservation}
\end{equation}
For the degraded token sequence $\mathbf{Z}_{\mathrm{deg}}$, the sufficient
stability condition becomes
\begin{equation}
    2L
    \left\|
    \mathbf{Z}_{\mathrm{deg}}
    -
    \mathbf{Z}_{\mathrm{ref}}
    \right\|_F
    <
    m(q,\mathbf{Z}_{\mathrm{ref}}).
    \label{eq:app_degraded_stability_condition}
\end{equation}
GeoAnchor produces a length-preserving correction
\begin{equation}
    \mathbf{Z}_{\mathrm{corr}}
    =
    H_{\theta}(\mathbf{Z}_{\mathrm{deg}},\mathbf{C}_{\mathrm{deg}})
    =
    \mathbf{Z}_{\mathrm{deg}}
    +
    \alpha_{\theta}
    G_{\theta}(\mathbf{Z}_{\mathrm{deg}},\mathbf{C}_{\mathrm{deg}})
    \in
    \mathbb{R}^{K_{\mathrm{deg}}\times d},
    \label{eq:app_geoanchor_correction}
\end{equation}
where $\alpha_{\theta}\in\mathbb{R}$ is the learnable global residual scale and
$G_{\theta}$ is the local restoration branch defined in the main text. Applying
Eq.~\eqref{eq:app_stability_condition} to $\mathbf{Z}_{\mathrm{corr}}$ gives
the sufficient reference-preservation condition
\begin{equation}
    2L
    \left\|
    \mathbf{Z}_{\mathrm{corr}}
    -
    \mathbf{Z}_{\mathrm{ref}}
    \right\|_F
    <
    m(q,\mathbf{Z}_{\mathrm{ref}}).
    \label{eq:app_recovery_condition}
\end{equation}
This result formalizes the central intervention principle of GeoAnchor:
prediction preservation is governed by the corrected token residual relative
to the frozen decoder's local decision margin, rather than by raw point-cloud
reconstruction fidelity. GeoAnchor therefore aims to return degraded tokens
to the local decision region around $\mathbf{Z}_{\mathrm{ref}}$; once the
stated condition is satisfied, the anchor-matched reference prediction is
preserved. 

\section{Benchmark and Dataset Details}
\label{app:benchmark_dataset}

This part documents the design of SQA3D-C and the real-domain evaluation
sets. SQA3D-C follows a paired construction in which only the 3D observation
is altered, while the language context and answer target remain unchanged.
This design isolates the effect of geometric degradation and supports direct
comparison among clean, degraded, and corrected inputs.

\subsection{Design Motivation and Degradation Taxonomy}
\label{app:degradation_taxonomy}

SQA3D-C is designed to diagnose where degraded geometry disrupts the
3D-LMM reasoning process, rather than merely report an aggregate performance
drop. We consider the following propagation chain:
\begin{equation}
    \text{3D observation}
    \rightarrow
    \text{point-cloud representation}
    \rightarrow
    \text{decoder-facing tokens}
    \rightarrow
    \text{spatial answer}.
\end{equation}
Because the decoder acts on projected tokens, degradations with similar
raw-space severity may produce different representation shifts and reasoning
failures. We therefore classify degradations according to their effects on
evidence availability and geometric fidelity, together with observation
reliability. Table~\ref{tab:app_degradation_taxonomy} summarizes the five
families used in SQA3D-C and their expected propagation through the reasoning
pipeline.

\begin{table}[t]
\centering
\scriptsize
\setlength{\tabcolsep}{3pt}
\renewcommand{\arraystretch}{1.15}
\caption{Degradation taxonomy of SQA3D-C. The five families capture distinct
ways in which geometric evidence may become unavailable, spatially inaccurate,
or unreliable before being converted into decoder-facing tokens.}
\label{tab:app_degradation_taxonomy}
\begin{tabular}{
@{}
p{0.115\textwidth}
p{0.125\textwidth}
p{0.155\textwidth}
p{0.155\textwidth}
p{0.145\textwidth}
p{0.170\textwidth}
@{}
}
\toprule
\textbf{Mechanism}
&
\textbf{Degradation family}
&
\textbf{Representative source}
&
\textbf{Effect on geometric evidence}
&
\textbf{Token-space consequence}
&
\textbf{Spatial-reasoning failure}
\\
\midrule

Evidence availability
&
Density sparsification
&
Sparse sensing, distant acquisition, or transmission compression
&
Reduces point support over otherwise observed surfaces
&
Weakens local feature support and yields incomplete token evidence
&
Object semantics may remain recognizable, while relation evidence becomes unstable
\\

\addlinespace[2pt]

Evidence availability
&
Partial observation crop
&
Limited field of view, occlusion, or incomplete scanning
&
Removes entire spatial regions rather than uniformly reducing density
&
Eliminates tokens or anchors associated with missing objects and context
&
Reasoning becomes underdetermined when task-relevant evidence is absent
\\

\addlinespace[2pt]

Geometry fidelity
&
Resolution quantization
&
Low-resolution sensing, voxelization, or coordinate compression
&
Discretizes continuous geometry and reduces metric precision
&
Blurs fine-grained spatial structure in the projected representation
&
Distance boundaries and directional relations may become ambiguous
\\

\addlinespace[2pt]

Geometry fidelity
&
Coordinate jitter
&
Sensor noise, registration error, calibration error, or pose uncertainty
&
Displaces observed points and perturbs relative coordinates
&
Causes token-anchor drift and alters local neighborhoods
&
Relative-position judgments become unstable despite preserved object evidence
\\

\addlinespace[2pt]

Evidence reliability
&
Ghost or outlier points
&
Multipath reflection, clutter, or false detection
&
Introduces measurements that do not correspond to the physical scene
&
Creates misleading local support and false token evidence
&
The model may infer nonexistent objects or incorrect relations
\\

\bottomrule
\end{tabular}
\end{table}

The taxonomy distinguishes degradations that may appear similar at the input
level but alter reasoning evidence in fundamentally different ways. Density
sparsification weakens geometric support across the observed scene, whereas
partial cropping may remove an entire object or its relational context.
Resolution quantization reduces metric precision, while coordinate jitter
displaces local structure and changes token neighborhoods. Ghost points differ
from both cases by injecting false evidence rather than weakening or
displacing valid observations. The five families therefore probe evidence
removal, geometric distortion, and evidence contamination rather than forming
a single severity continuum.

The taxonomy is defined at the point-cloud representation level rather than
for a particular sensing device. Sensor-specific errors are represented
through their dominant geometric consequence; for example, limited acquisition
may produce sparsity, calibration error may appear as coordinate drift, and
multipath measurements may generate ghost points. This abstraction enables
the same protocol to evaluate different 3D-LMM backbones and sensing domains
without requiring a separate physical simulator for each sensor. Random point
dropout is subsumed by density sparsification, whereas global rotation is
excluded because it primarily tests coordinate-frame alignment rather than
observation-quality degradation.

This mechanism-based design enables SQA3D-C to distinguish failures caused by
missing evidence from those caused by recoverable representation drift. It
also provides the basis for relating each input degradation to token-space
perturbation and subsequent answer instability, making the benchmark a
diagnostic instrument rather than a collection of corruption settings.

\begin{figure}[t]
    \centering
    \includegraphics[width=\linewidth]{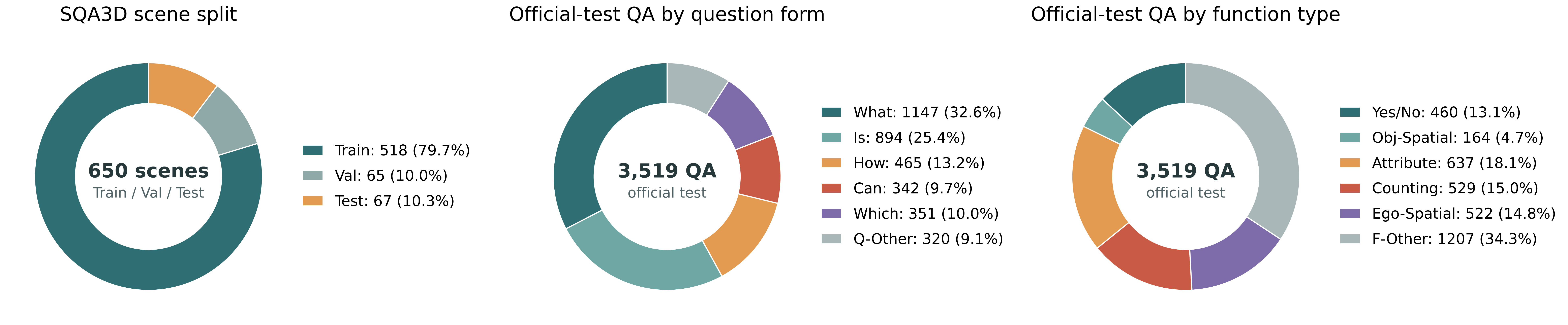}
    \caption{
    Dataset and question-type composition used in SQA3D-C evaluation.
    The left donut shows the official SQA3D scene split, while the middle and
    right donuts summarize the official-test QA distribution under question-form
    and function-type taxonomies, respectively.
    }
    \label{fig:app_sqa3dc_dataset_distribution}
\end{figure} 

\begin{figure*}[t]
    \centering

    \begin{subfigure}[t]{0.26\textwidth}
        \centering
        \includegraphics[width=\linewidth]{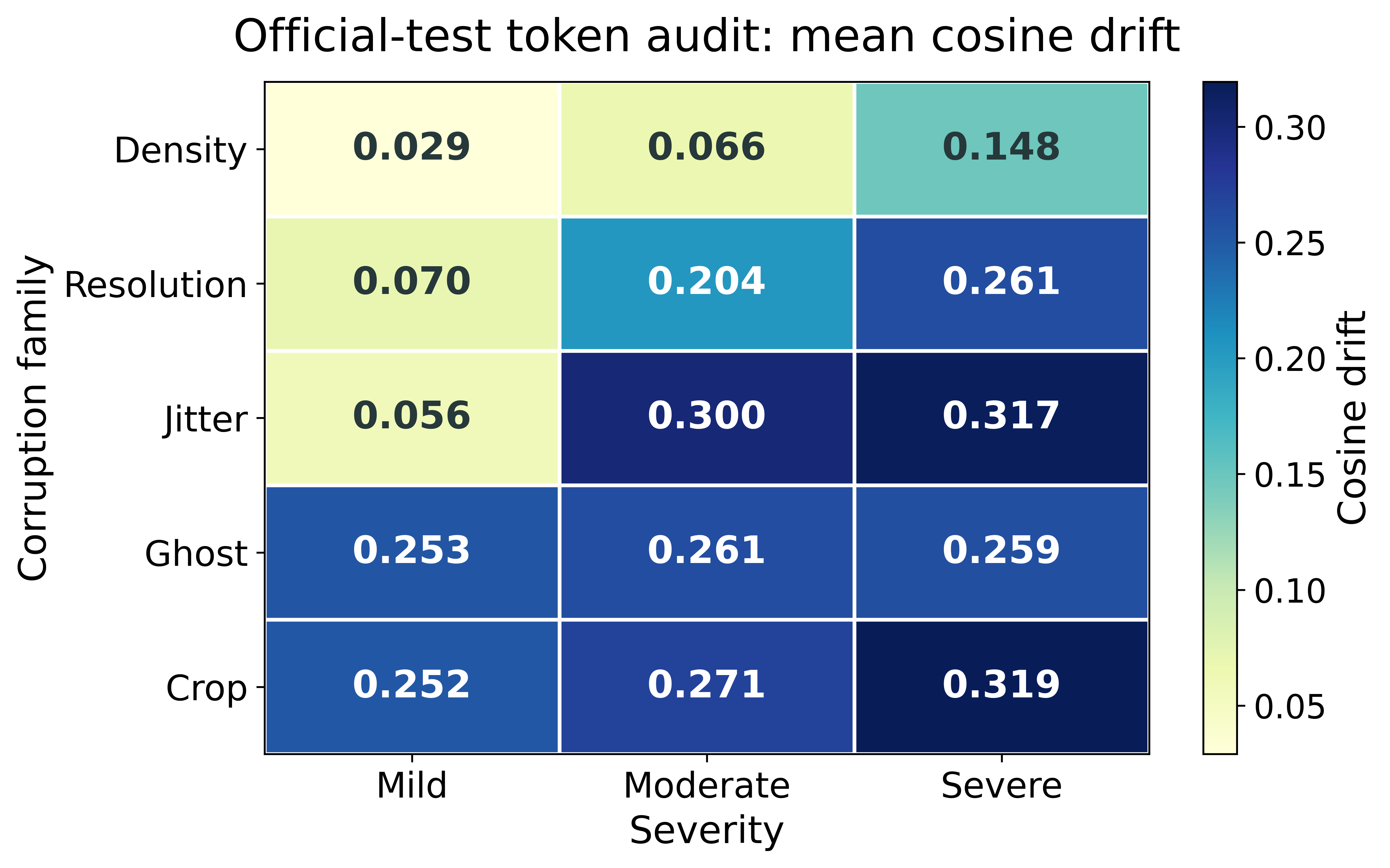}
        \caption{Cosine drift.}
        \label{fig:app_heatmap_cosine}
    \end{subfigure}
    \hfill
    \begin{subfigure}[t]{0.26\textwidth}
        \centering
        \includegraphics[width=\linewidth]{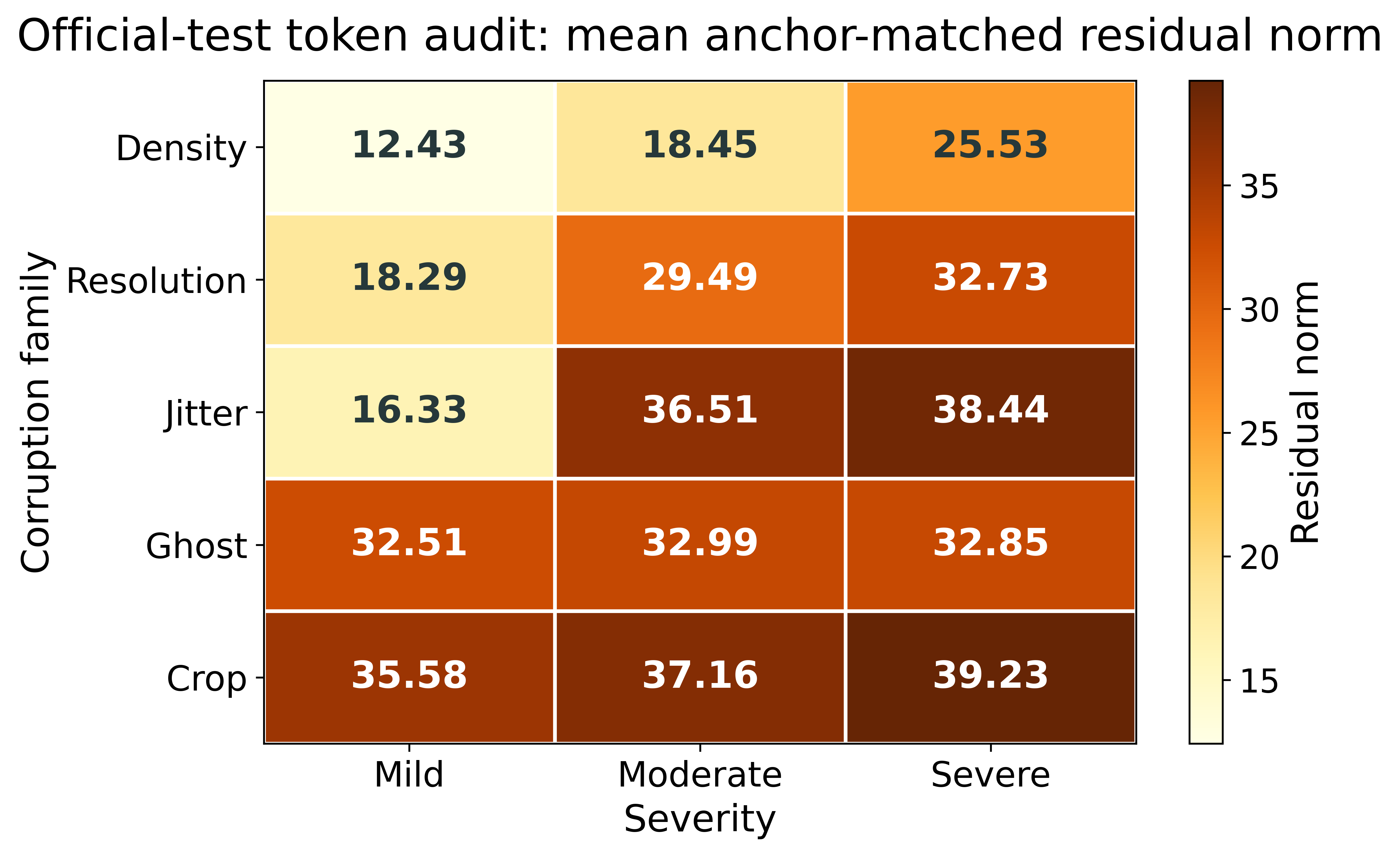}
        \caption{Residual norm.}
        \label{fig:app_heatmap_residual}
    \end{subfigure}
    \hfill
    \begin{subfigure}[t]{0.22\textwidth}
        \centering
        \includegraphics[width=\linewidth]{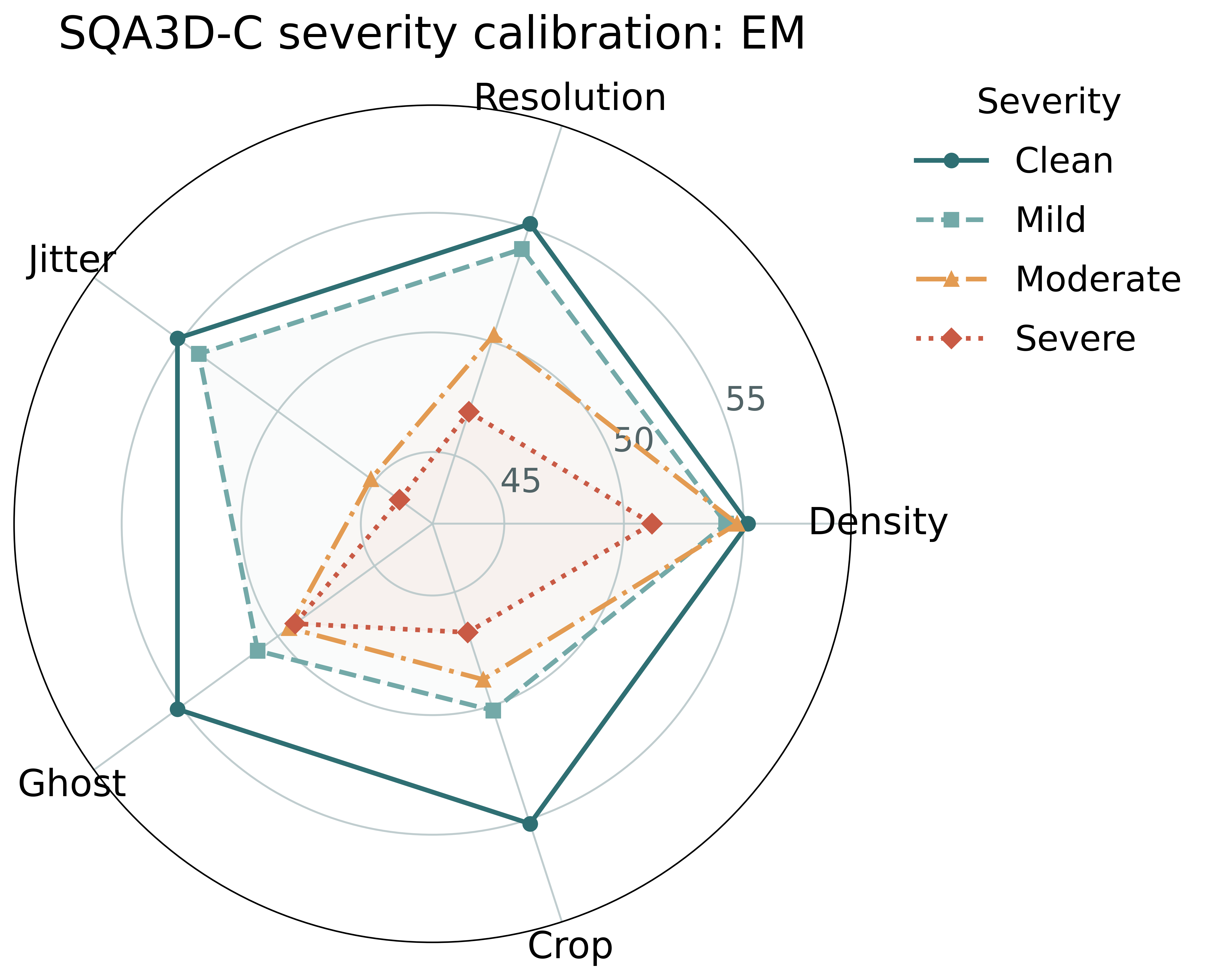}
        \caption{Raw EM.}
        \label{fig:app_radar_em}
    \end{subfigure}
    \hfill
    \begin{subfigure}[t]{0.22\textwidth}
        \centering
        \includegraphics[width=\linewidth]{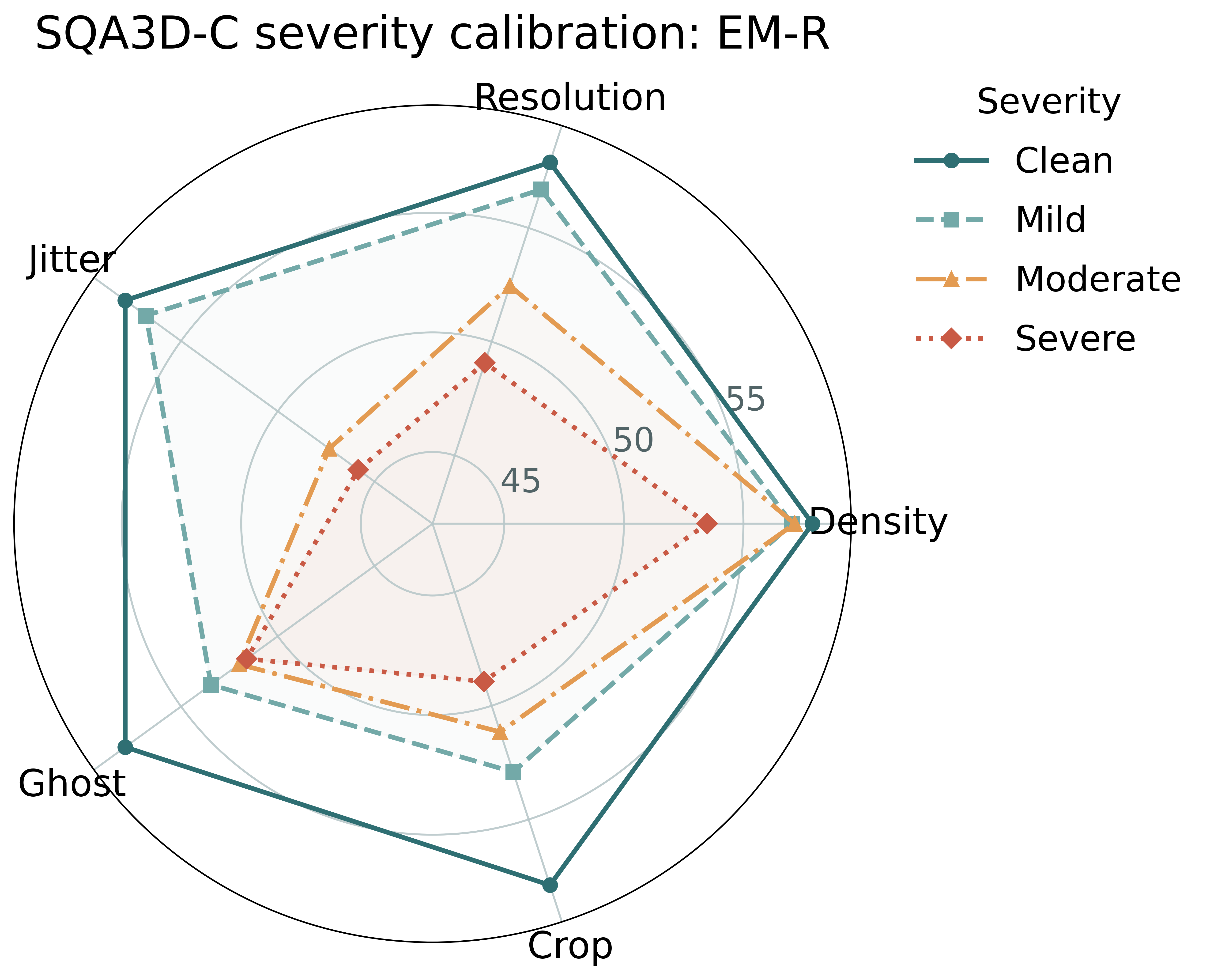}
        \caption{Raw EM-R.}
        \label{fig:app_radar_emr}
    \end{subfigure}

    \caption{
    Official-test severity calibration of SQA3D-C at the token and task levels.
    The heatmaps show that mild, moderate, and severe corruptions induce
    measurable decoder-facing token perturbations, with cosine drift measuring
    feature-direction change and residual norm measuring displacement magnitude.
    The radar charts further show that different corruption families lead to
    distinct EM and EM-R degradation profiles, supporting the diagnostic value
    of SQA3D-C beyond a single aggregate robustness score.
    }
    \label{fig:app_sqa3dc_severity_calibration}
\end{figure*}

\subsection{SQA3D-C Construction, Scale, and Calibration}
\label{app:sqa3d_split}

This section documents the construction scale, reproducibility protocol, and
severity calibration of SQA3D-C. The central challenge is to perturb the 3D
evidence in a controlled manner while preserving the language-conditioned
reasoning task, and to ensure that severity levels defined by different
operators induce meaningful rather than merely nominal changes.

\paragraph{Dataset scope and split integrity.}
SQA3D is particularly suitable for degradation-aware evaluation because it
requires an agent to first ground its described position and orientation in a
3D scene, and then reason about the surrounding environment. Its 650 ScanNet scenes contain 33,403 question--answer pairs
grounded in diverse situated contexts, providing a substantially richer test
of relation-dependent reasoning than object recognition alone. SQA3D-C extends
this setting to imperfect observations, testing whether the geometry required
for situated reasoning survives point-cloud degradation. The official
train/validation/test splits contain 518/65/67 scenes and
26,623/3,261/3,519 QA pairs, respectively; we preserve these scene-level
partitions so that clean and degraded variants of the same scene never cross
split boundaries.

\paragraph{Paired degradation and reproducibility.}
For each sample, SQA3D-C modifies only the point-cloud observation while
retaining the original situation description, question, and answer annotation.
Each clean sample is expanded across five degradation families and three
severity levels, yielding 15 paired settings under an identical language
context. On the official test split, this construction produces 1,005
scene--setting pairs and 52,785 QA--setting evaluations.

Each benchmark record retains its source-scene identifier together with the
degradation family and severity parameters, as well as the random state used
when applicable. The same generated point cloud is reused across evaluated
models, ensuring that cross-model differences are not caused by independently
sampled degradation. Table~\ref{tab:app_sqa3dc_corruption_parameters} reports
the complete operator parameters used for benchmark generation.

\paragraph{Evaluation coverage.}
Figure~\ref{fig:app_sqa3dc_dataset_distribution} summarizes the scene and QA
composition of SQA3D-C. The benchmark inherits the official SQA3D scene split,
while the test-set questions are characterized using complementary
question-form and function-type taxonomies. This analysis verifies that the
reported robustness results cover diverse linguistic structures and reasoning
functions rather than reflecting a single dominant query category.

\paragraph{Severity calibration.}
Raw degradation parameters are not directly comparable across families: a
jitter standard deviation, a retention ratio, and a crop extent describe
different physical changes. We therefore calibrate severity through both
representation-level and task-level responses, as shown in
Figure~\ref{fig:app_sqa3dc_severity_calibration}. Token residual norms quantify
the magnitude of displacement from the clean reference, whereas cosine drift
captures changes in feature direction. The corresponding EM and EM-R profiles
show how these representation shifts translate into family-specific reasoning
degradation.

This joint calibration confirms that the mild, moderate, and severe settings
produce measurable changes at the decoder-facing interface without reducing
the benchmark to a single corruption scale. Together with paired generation
and split-preserving reuse, it makes SQA3D-C a reproducible diagnostic
benchmark for separating degradation mechanism, token-space disruption, and
spatial-answer failure.

\begin{table}[t]
\centering
\caption{SQA3D-C corruption severity settings.}
\label{tab:app_sqa3dc_corruption_parameters}
\small
\setlength{\tabcolsep}{4pt}
\begin{tabular}{lcccc}
\toprule
Corruption & Parameter & Mild & Moderate & Severe \\
\midrule
Density sparsification & Retention ratio & 0.50 & 0.25 & 0.10 \\
Resolution quantization & Voxel size (m) & 0.02 & 0.05 & 0.10 \\
Coordinate jitter & Gaussian std. (m) & 0.01 & 0.03 & 0.05 \\
Ghost outlier & Outlier ratio & 0.05 & 0.10 & 0.20 \\
Partial observation crop & Crop-side ratio & 0.80 & 0.60 & 0.40 \\
\bottomrule
\end{tabular}
\end{table}

\begin{table}[t]
\centering
\caption{Dataset and evaluation statistics.}
\label{tab:app_dataset_statistics}
\small
\setlength{\tabcolsep}{4pt}
\begin{tabular}{lccc}
\toprule
Dataset / setting & Scenes or contexts & QA / records & Usage \\
\midrule
SQA3D train & 518 scenes & 26,623 QA & Training split \\
SQA3D val & 65 scenes & 3,261 QA & Validation split \\
SQA3D test & 67 scenes & 3,519 QA & Official test \\
SQA3D-C test & 1,005 scene-settings & 52,785 QA-settings & Robustness evaluation \\
ARKitScenes-SQA & 50 captures & 987 records & Real-domain transfer \\
MMVR-SQA & 50 contexts & 500 records & Real-domain transfer \\
\bottomrule
\end{tabular}
\end{table}

\subsection{Construction of ARKitScenes-SQA and MMVR-SQA}
\label{app:realdomain_construction}

To evaluate transfer beyond synthetic SQA3D-C degradation, we construct two
SQA3D-compatible diagnostic sets from real sensing data: ARKitScenes-SQA and
MMVR-SQA. The main challenge is to make heterogeneous observations comparable
under a common reasoning protocol without exposing privileged annotations to
the model. We therefore require every question to be grounded in a
deterministically verifiable geometric predicate, while converting both
domains to the same 3D-LMM input and EM/EM-R evaluation interface. We use
``scene'' as the common unit: one RGB-D capture for ARKitScenes-SQA and one
radar context for MMVR-SQA.

\paragraph{Shared construction protocol.}
Scene annotations are used only offline to generate questions and verify their
answers. Each record is retained only when its predicate is well defined and
the answer can be deterministically normalized. The visual model receives only
the converted point cloud; object layouts and other construction metadata are
withheld. Both datasets are split by scene so that records derived from the
same underlying geometry never appear in both development and test subsets.
The development subsets are used only for sanity checks and pipeline
debugging, while all reported real-domain results use the held-out test
subsets.

\paragraph{ARKitScenes-SQA.}
ARKitScenes-SQA is constructed from mobile RGB-D reconstructions paired with
SpatialLM object layouts. We parse object labels and oriented geometry from
the layouts, and retain scenes with valid spatial structure and sufficient
object coverage. Fifty scenes are selected using a fixed random seed, producing
987 records grounded in object existence, identity, multiplicity, and spatial
relations, together with navigation or affordance predicates.

The reconstructed point clouds are converted to the 3D-LMM input format through
voxel representative selection while preserving the original RGB values.
The resulting dataset contains 10 development scenes with 199 records and
40 test scenes with 788 records.

\paragraph{MMVR-SQA.}
MMVR-SQA is constructed from 50 MMVR P1 radar scenes. To bridge the sensing
interface, we convert radar heatmaps into pseudo-XYZ point clouds: selected
high-response cells from the horizontal heatmap determine horizontal and depth
coordinates, while the vertical heatmap provides elevation. Neutral pseudo-RGB
values are assigned to the resulting points, and radar intensity is retained
only as metadata. Bounding boxes and related annotations are used exclusively
for record generation.

Because MMVR P1 primarily contains person instances, its templates emphasize
existence and multiplicity, together with coarse spatial and body-configuration
reasoning. We generate 10 records per scene, yielding 500 records in total.
The scene-disjoint split contains 10 development scenes with 100 records and
40 test scenes with 400 records.

\paragraph{Diagnostic significance.}
The two datasets isolate complementary real-domain shifts. ARKitScenes-SQA
tests transfer from ScanNet-style data to imprecise mobile-device
reconstructions, whereas MMVR-SQA introduces a stronger sensing shift through
radar-derived geometry. Together, they provide a unified and leakage-controlled
test of whether token-space restoration learned only from SQA3D-C transfers
across reconstruction and sensing domains without real-domain tuning.

\section{Additional Validation and Robustness Diagnostics}
\label{app:validation_robustness_diagnostics}

\begin{figure*}[t]
    \centering
    \includegraphics[width=\textwidth]
    {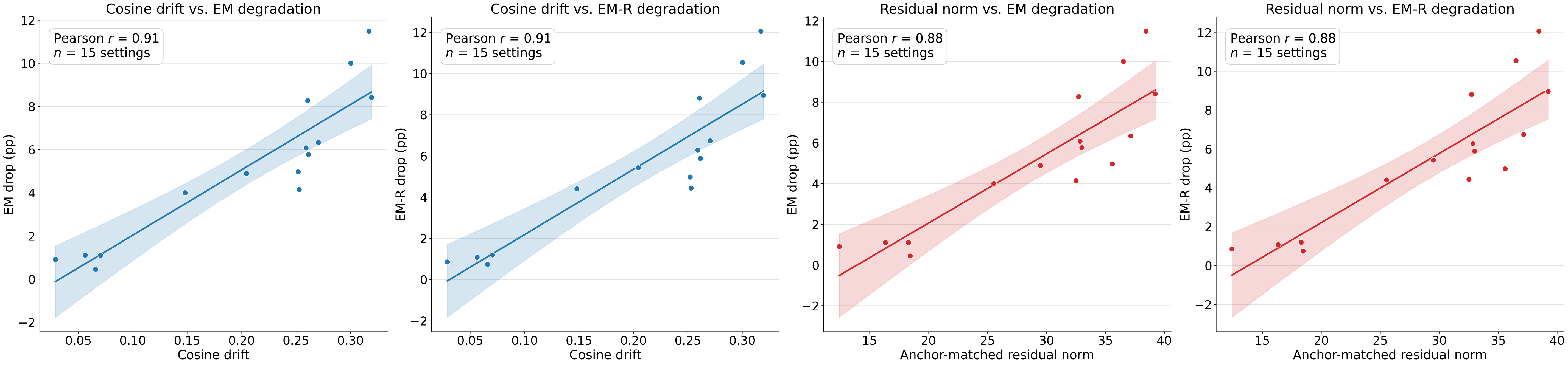}
    \caption{
    Setting-level association between decoder-facing token perturbation and
    performance degradation on SQA3D-C. The top row relates mean cosine drift
    to EM and EM-R drops, while the bottom row uses the anchor-matched token
    residual norm. Each point represents one corruption-family--severity
    setting among the 15 benchmark settings. Solid lines denote least-squares
    fits, and shaded regions indicate the corresponding 95\% confidence
    intervals. 
    }
    \label{fig:app_token_drift_answer_drop}
\end{figure*}

\subsection{Margin-Based Stability and Recoverability}
Figure~\ref{fig:app_token_drift_answer_drop} first examines whether
point-cloud degradation is reflected in the representations consumed by the
frozen language decoder. Across the 15 SQA3D-C corruption--severity settings,
both mean cosine drift and the anchor-matched residual norm exhibit strong
positive associations with EM and EM-R degradation. The Pearson correlations
reach approximately \(0.91\) for cosine drift and \(0.88\) for residual norm,
indicating that settings producing larger decoder-facing token deviations also
tend to cause larger task-level performance losses. The two token metrics
capture complementary aspects of representation change: cosine drift reflects
directional misalignment, whereas the residual norm measures the magnitude of
the deviation from the clean-token reference. The result suggests that raw corruption severity becomes relevant to spatial
reasoning through its effect on decoder-facing token evidence. Furthermore, this association identifies the decoder-facing token space as a
task-proximal intervention point, since all effects of point-cloud degradation
on the frozen decoder are mediated through these representations. This association motivates direct restoration of decoder-facing
tokens to recover task-relevant spatial evidence.

\begin{figure*}[t]
    \centering
    \begin{subfigure}[t]{0.495\textwidth}
        \centering
        \includegraphics[width=\linewidth]
        {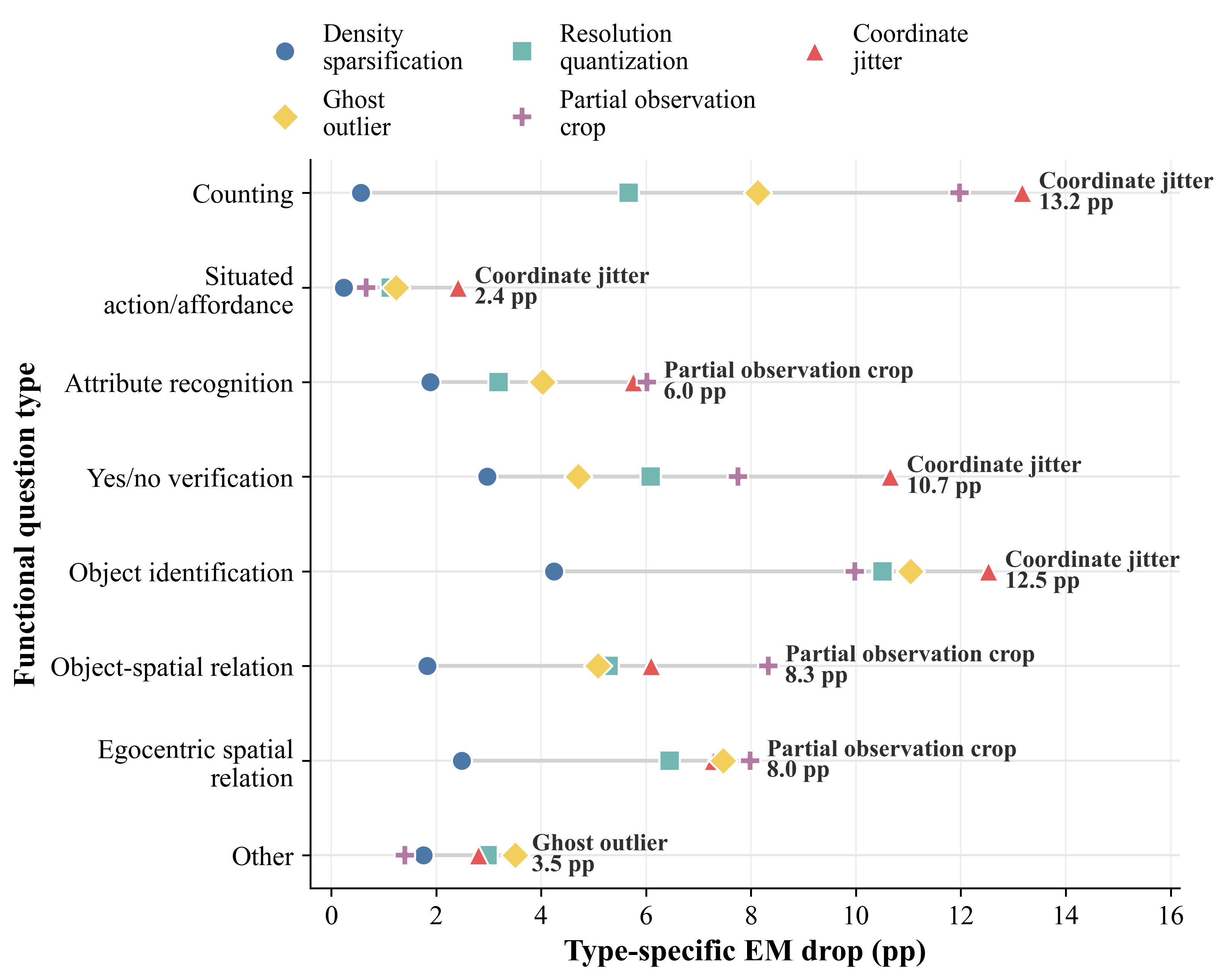}
        \caption{
        Type-specific EM drops under the five degradation families.
        Each marker denotes one family, and the annotation identifies the
        largest degradation for each functional question type.
        }
        \label{fig:app_corruption_vulnerability_ranking}
    \end{subfigure}
    \hfill
    \begin{subfigure}[t]{0.495\textwidth}
        \centering
        \includegraphics[width=\linewidth]
        {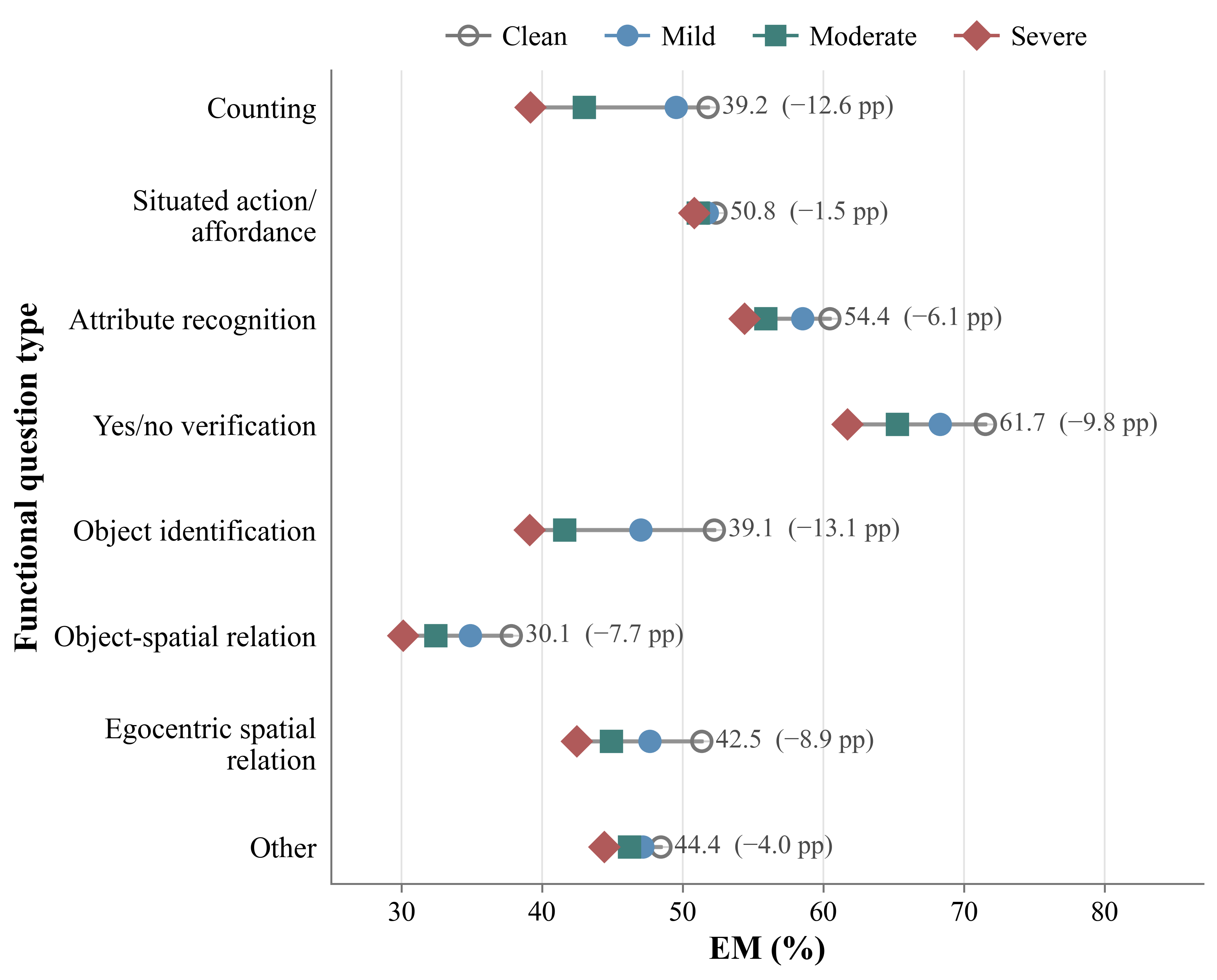}
        \caption{
        Functional-type EM under clean input and increasing degradation
        severity. The value beside each row reports the severe-setting EM and
        its absolute decrease from the clean reference.
        }
        \label{fig:app_function_type_severity_curve}
    \end{subfigure}
    \caption{
    Function-level robustness analysis on SQA3D-C.
    Left: different reasoning functions exhibit distinct vulnerability profiles
    across degradation families. Right: their performance trajectories from
    clean input to severe degradation reveal substantial differences in
    degradation sensitivity. Together, the results show that aggregate accuracy
    obscures both corruption-specific failure modes and function-dependent
    robustness.
    }
    \label{fig:app_function_level_robustness}
\end{figure*}
\subsection{Question-Type Robustness Profiles}
\paragraph{Function-dependent degradation vulnerability.}
Figure~\ref{fig:app_function_level_robustness} complements the aggregate
benchmark results by examining whether different reasoning functions fail
under the same degradation mechanisms. As shown in
Figure~\ref{fig:app_corruption_vulnerability_ranking}, the dominant corruption
varies across question types. Coordinate jitter produces the largest loss for
counting, yes/no verification, and object identification, indicating that these
functions are highly sensitive to displaced local geometry. Partial observation
crop is more damaging to object-spatial and egocentric relations, where the
answer depends on spatial context that may be removed rather than merely
distorted. Situated action or affordance questions exhibit a smaller spread,
suggesting lower sensitivity to the evaluated geometric perturbations. Figure~\ref{fig:app_function_type_severity_curve} further shows that these
differences persist as degradation becomes stronger. Counting and object
identification experience the largest severe-setting declines, while
object-spatial and egocentric reasoning also degrade substantially. In contrast,
situated action or affordance remains comparatively stable. The vulnerability
of a functional category therefore depends not only on degradation magnitude,
but also on how the corruption interacts with the evidence required by that
reasoning function.

These results strengthen the diagnostic contribution of SQA3D-C. A single
aggregate score cannot distinguish whether performance loss arises from
displaced geometry or missing relational context. By jointly resolving
degradation family and reasoning function, SQA3D-C exposes which geometric
failure mechanism disrupts each type of spatial decision.

\begin{figure*}[http]
    \centering
    \includegraphics[width=\textwidth]
    {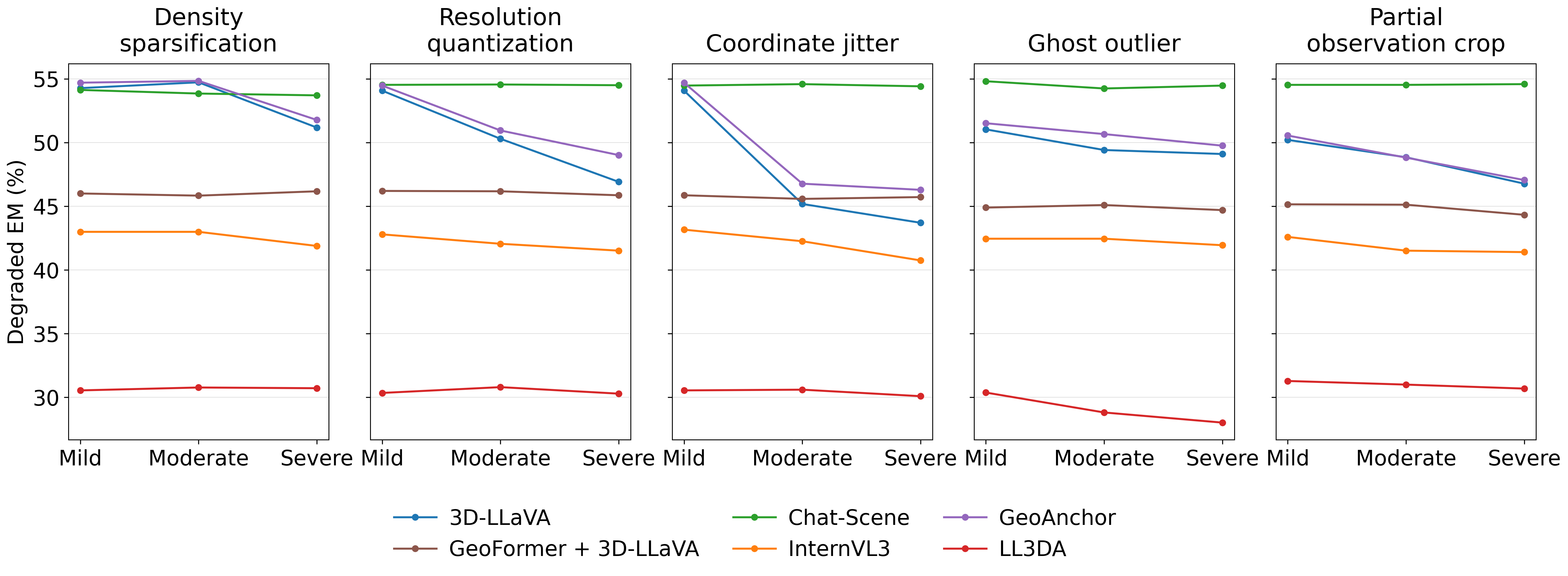}
    \caption{
    Cross-model severity-response curves on SQA3D-C. Each panel reports
    degraded EM under mild, moderate, and severe levels of one corruption
    family. 
    }
    \label{fig:app_cross_model_severity_response_em}
\end{figure*}
\subsection{Cross-Model and Cross-Route Robustness}

Figure~\ref{fig:app_cross_model_severity_response_em} demonstrates that
SQA3D-C reveals substantially more than an average corruption-induced accuracy
drop. GeoFormer+3D-LLaVA, InternVL3, and LL3DA exhibit relatively flat severity curves, but their absolute degraded performance remains substantially lower. Their limited variation therefore reflects stability around a low capability ceiling rather than strong, useful robustness. In contrast, Chat-Scene maintains both high accuracy and broad stability, while 3D-LLaVA shows pronounced sensitivity to resolution quantization and coordinate jitter. GeoAnchor consistently improves the 3D-LLaVA baseline across corruption families and severity levels, demonstrating robust recovery beyond a single degradation regime.

\begin{figure*}[htbp]
    \centering
    \includegraphics[width=\textwidth]
    {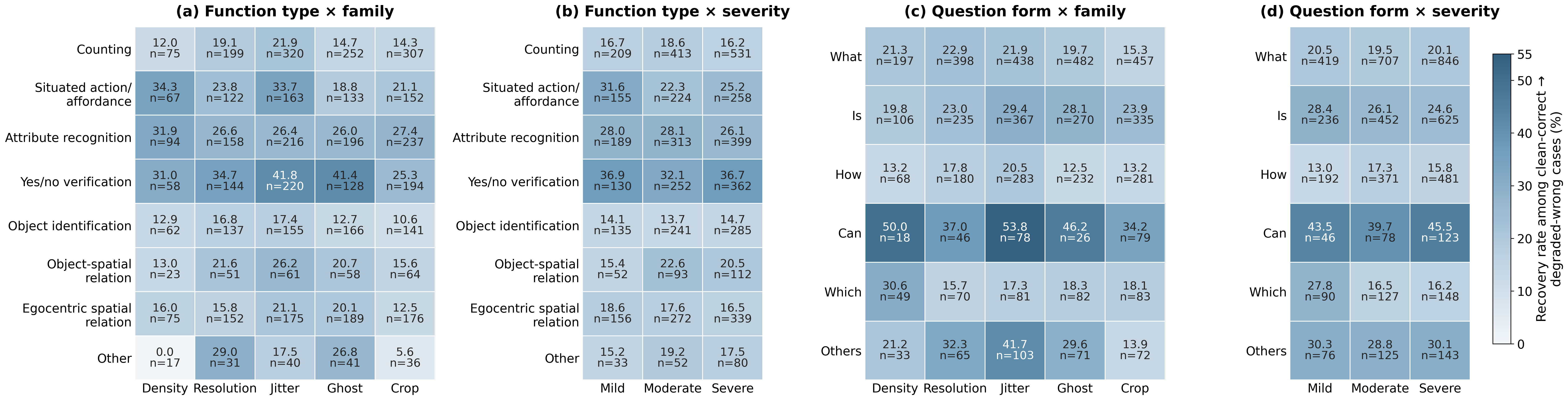}
    \caption{
    Localization of GeoAnchor recovery across question categories and degradation
    regimes. Each cell reports the recovery rate among clean-correct cases that
    become incorrect after degradation, together with the corresponding number of
    QA-setting pairs. Recovery varies substantially with both question demand and
    corruption family, while showing limited monotonicity with severity.
    }
    \label{fig:app_geoanchor_recovery_localization}
\end{figure*}
\begin{figure*}[htbp]
    \centering
    \includegraphics[width=\textwidth]
    {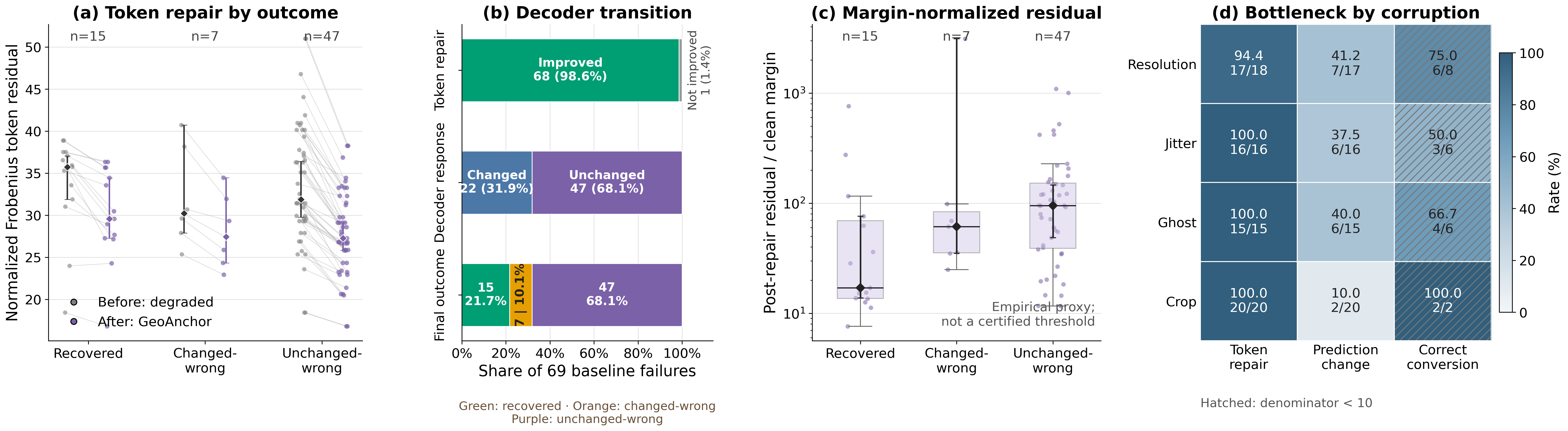}
    \caption{
    Mechanism diagnostic for GeoAnchor on the controlled-validation subset.
The panels compare token restoration across behavioral outcomes, trace the
transition from representation recovery to answer correction, examine
margin-normalized residuals, and localize the dominant bottleneck across
degradation families.
    }
    \label{fig:app_geoanchor_recovery_mechanism}
\end{figure*}
\section{Applicability Boundaries and Failure Modes of GeoAnchor}
\label{app:geoanchor_limitations}

This part examines the conditions under which GeoAnchor provides limited
reasoning recovery. Figure~\ref{fig:app_geoanchor_recovery_localization} examines whether the gains
of GeoAnchor are uniformly distributed or concentrated in particular
question--degradation combinations. Recovery is relatively strong for
yes/no verification, situated action/affordance, and attribute recognition,
whereas counting and object identification remain substantially less
recoverable. The recovery pattern also depends more strongly on corruption
family than on severity alone: the rates are often non-monotonic across mild,
moderate, and severe settings, while the same question type can respond very
differently to coordinate distortion and partial observation. The question-form
analysis shows a similar concentration for \emph{Can} questions, although several
of these cells have smaller denominators and should be interpreted cautiously.
Beyond the aggregate improvements reported in the main text, this analysis
shows that GeoAnchor does not provide a uniform accuracy offset; its benefit is
conditioned by the reasoning demand of the question as well as the type of
evidence disrupted by degradation.

Figure~\ref{fig:app_geoanchor_recovery_mechanism} further investigates why
improved token alignment does not always translate into answer recovery. Among
the 69 clean-correct cases that fail after degradation, GeoAnchor reduces the
global token residual in 68 cases, yet changes the decoder prediction in only
22 cases and restores the correct answer in 15. The dominant empirical
bottleneck therefore lies between representation repair and decoder response:
most corrected representations become closer to the clean-token reference
without altering the original erroneous output. Recovered cases also tend to
have lower post-repair residuals relative to their clean decision margins,
whereas the substantial overlap across outcomes confirms that global residual
reduction alone is insufficient to determine recovery. The corruption-wise
analysis reinforces this distinction, particularly for crop, where token repair
remains frequent but prediction changes are rare. This supplements the main results by showing that another important problem lies
 in the frozen model's ability to translate
repaired representations into corrected decisions. This finding suggests that
future robust 3D-LMMs should couple token restoration with decoder-aware,
task-conditioned objectives that explicitly target decision-relevant evidence
and margins.

%% file: main.bbl
\begin{thebibliography}{40}
\providecommand{\natexlab}[1]{#1}

\bibitem[{Achlioptas et~al.(2020)Achlioptas, Abdelreheem, Xia, Elhoseiny, and
  Guibas}]{referit3d}
Achlioptas, P.; Abdelreheem, A.; Xia, F.; Elhoseiny, M.; and Guibas, L.~J.
  2020.
\newblock {ReferIt3D}: Neural Listeners for Fine-Grained {3D} Object
  Identification in Real-World Scenes.
\newblock In \emph{Proceedings of the European Conference on Computer Vision
  (ECCV)}, 422--440.

\bibitem[{Azuma et~al.(2022)Azuma, Miyanishi, Kurita, and Kawanabe}]{scanqa}
Azuma, D.; Miyanishi, T.; Kurita, S.; and Kawanabe, M. 2022.
\newblock {ScanQA}: {3D} Question Answering for Spatial Scene Understanding.
\newblock In \emph{Proceedings of the IEEE/CVF Conference on Computer Vision
  and Pattern Recognition (CVPR)}, 19129--19139.

\bibitem[{Bai et~al.(2023)Bai, Bai, Chu, Cui, Dang, Deng, Fan et~al.}]{qwen}
Bai, J.; Bai, S.; Chu, Y.; Cui, Z.; Dang, K.; Deng, X.; Fan, Y.; et~al. 2023.
\newblock {Qwen} Technical Report.
\newblock \emph{arXiv preprint arXiv:2309.16609}.

\bibitem[{Baruch et~al.(2021)Baruch, Chen, Dehghan, Dimry, Feigin, Fu, Gebauer,
  Joffe, Kurz, Schwartz, and Shulman}]{baruch2021arkitscenes}
Baruch, G.; Chen, Z.; Dehghan, A.; Dimry, T.; Feigin, Y.; Fu, P.; Gebauer, T.;
  Joffe, B.; Kurz, D.; Schwartz, A.; and Shulman, E. 2021.
\newblock {ARKitScenes}: A Diverse Real-World Dataset for 3D Indoor Scene
  Understanding Using Mobile {RGB-D} Data.
\newblock In \emph{Advances in Neural Information Processing Systems (NeurIPS),
  Datasets and Benchmarks Track}, volume~34.

\bibitem[{Caesar et~al.(2020)Caesar, Bankiti, Lang, Vora, Liong, Xu, Krishnan,
  Pan, Baldan, and Beijbom}]{nuscenes}
Caesar, H.; Bankiti, V.; Lang, A.~H.; Vora, S.; Liong, V.~E.; Xu, Q.; Krishnan,
  A.; Pan, Y.; Baldan, G.; and Beijbom, O. 2020.
\newblock {nuScenes}: A Multimodal Dataset for Autonomous Driving.
\newblock In \emph{Proceedings of the IEEE/CVF Conference on Computer Vision
  and Pattern Recognition (CVPR)}, 11621--11631.

\bibitem[{Chen et~al.(2026)Chen, Xu, Zhou, and Huang}]{pointllm_r}
Chen, C.; Xu, Q.; Zhou, W.; and Huang, H. 2026.
\newblock {PointLLM-R}: Enhancing {3D} Point Cloud Reasoning via
  Chain-of-Thought.
\newblock In \emph{{ACM SIGGRAPH} Conference Papers (SIGGRAPH Conference Papers
  '26)}, 1--12. ACM.

\bibitem[{Chen, Chang, and Nie{\ss}ner(2020)}]{scanrefer}
Chen, D.~Z.; Chang, A.~X.; and Nie{\ss}ner, M. 2020.
\newblock {ScanRefer}: {3D} Object Localization in {RGB-D} Scans Using Natural
  Language.
\newblock In \emph{Proceedings of the European Conference on Computer Vision
  (ECCV)}, 202--221.

\bibitem[{Chen et~al.(2024)Chen, Chen, Zhang, Li, Yu, Fei, Zhu, Fan, and
  Chen}]{ll3da}
Chen, S.; Chen, X.; Zhang, C.; Li, M.; Yu, G.; Fei, H.; Zhu, H.; Fan, J.; and
  Chen, T. 2024.
\newblock {LL3DA}: Visual Interactive Instruction Tuning for Omni-{3D}
  Understanding, Reasoning, and Planning.
\newblock In \emph{Proceedings of the IEEE/CVF Conference on Computer Vision
  and Pattern Recognition (CVPR)}, 26428--26438.

\bibitem[{Cisse et~al.(2017)Cisse, Bojanowski, Grave, Dauphin, and
  Usunier}]{cisse2017parseval}
Cisse, M.; Bojanowski, P.; Grave, E.; Dauphin, Y.; and Usunier, N. 2017.
\newblock Parseval Networks: Improving Robustness to Adversarial Examples.
\newblock In \emph{Proceedings of the International Conference on Machine
  Learning (ICML)}, volume~70 of \emph{Proceedings of Machine Learning
  Research}, 854--863. PMLR.

\bibitem[{Deng et~al.(2025)Deng, He, Jiang, Wang, Dayoub, and
  Reid}]{threed_llava}
Deng, J.; He, T.; Jiang, L.; Wang, T.; Dayoub, F.; and Reid, I. 2025.
\newblock {3D-LLaVA}: Towards Generalist {3D} {LMMs} with Omni Superpoint
  Transformer.
\newblock In \emph{Proceedings of the IEEE/CVF Conference on Computer Vision
  and Pattern Recognition (CVPR)}, 3772--3782.

\bibitem[{Geiger, Lenz, and Urtasun(2012)}]{kitti}
Geiger, A.; Lenz, P.; and Urtasun, R. 2012.
\newblock Are We Ready for Autonomous Driving? The {KITTI} Vision Benchmark
  Suite.
\newblock In \emph{Proceedings of the IEEE Conference on Computer Vision and
  Pattern Recognition (CVPR)}, 3354--3361.

\bibitem[{Hendrycks and Dietterich(2019)}]{imagenet_c}
Hendrycks, D.; and Dietterich, T. 2019.
\newblock Benchmarking Neural Network Robustness to Common Corruptions and
  Perturbations.
\newblock In \emph{Proceedings of the International Conference on Learning
  Representations (ICLR)}.

\bibitem[{Hong et~al.(2023)Hong, Zhen, Chen, Zheng, Du, Chen, and
  Gan}]{threed_llm}
Hong, Y.; Zhen, H.; Chen, P.; Zheng, S.; Du, Y.; Chen, Z.; and Gan, C. 2023.
\newblock {3D-LLM}: Injecting the {3D} World into Large Language Models.
\newblock In \emph{Advances in Neural Information Processing Systems
  (NeurIPS)}, volume~36, 20482--20494.

\bibitem[{Huang et~al.(2024{\natexlab{a}})Huang, Chen, Wang, Huang, Xu, Wang,
  Liu, Cheng, Zhao, Pang, and Zhao}]{chat_scene}
Huang, H.; Chen, Y.; Wang, Z.; Huang, R.; Xu, R.; Wang, T.; Liu, L.; Cheng, X.;
  Zhao, Y.; Pang, J.; and Zhao, Z. 2024{\natexlab{a}}.
\newblock {Chat-Scene}: Bridging {3D} Scene and Large Language Models with
  Object Identifiers.
\newblock In \emph{Advances in Neural Information Processing Systems
  (NeurIPS)}, volume~37, 113991--114017.

\bibitem[{Huang et~al.(2024{\natexlab{b}})Huang, Yong, Ma, Linghu, Li, Wang,
  Li, Zhu, Jia, and Huang}]{leo}
Huang, J.; Yong, S.; Ma, X.; Linghu, X.; Li, P.; Wang, Y.; Li, Q.; Zhu, S.-C.;
  Jia, B.; and Huang, S. 2024{\natexlab{b}}.
\newblock An Embodied Generalist Agent in {3D} World.
\newblock In \emph{Proceedings of the International Conference on Machine
  Learning (ICML)}, volume 235 of \emph{Proceedings of Machine Learning
  Research}, 20413--20451. PMLR.

\bibitem[{Kong et~al.(2023)Kong, Liu, Li, Chen, Zhang, Ren, Pan, Chen, and
  Liu}]{kong2023robo3d}
Kong, L.; Liu, Y.; Li, X.; Chen, R.; Zhang, W.; Ren, J.; Pan, L.; Chen, K.; and
  Liu, Z. 2023.
\newblock {Robo3D}: Towards Robust and Reliable 3D Perception against
  Corruptions.
\newblock In \emph{Proceedings of the IEEE/CVF International Conference on
  Computer Vision (ICCV)}, 19994--20006.

\bibitem[{Lang et~al.(2019)Lang, Vora, Caesar, Zhou, Yang, and
  Beijbom}]{pointpillars}
Lang, A.~H.; Vora, S.; Caesar, H.; Zhou, L.; Yang, J.; and Beijbom, O. 2019.
\newblock {PointPillars}: Fast Encoders for Object Detection from Point Clouds.
\newblock In \emph{Proceedings of the IEEE/CVF Conference on Computer Vision
  and Pattern Recognition (CVPR)}, 12697--12705.

\bibitem[{Liu et~al.(2026)Liu, Xuan, Wang, Yokoya, Shao, and
  Lu}]{direction_aware_3dllm}
Liu, Q.; Xuan, W.; Wang, J.; Yokoya, N.; Shao, L.; and Lu, S. 2026.
\newblock Direction-aware {3D} Large Multimodal Models.
\newblock \emph{arXiv preprint arXiv:2602.19063}.

\bibitem[{Ma et~al.(2026)Ma, Sun, Chen, Bhalgat, Gu, Chang, Armeni, Laina,
  Peng, and Prisacariu}]{real3dqa}
Ma, X.; Sun, T.; Chen, S.; Bhalgat, Y.; Gu, J.; Chang, A.~X.; Armeni, I.;
  Laina, I.; Peng, S.; and Prisacariu, V.~A. 2026.
\newblock Do {3D} Large Language Models Really Understand {3D} Spatial
  Relationships?
\newblock \emph{arXiv preprint arXiv:2603.23523}.

\bibitem[{Ma et~al.(2023)Ma, Yong, Zheng, Li, Liang, Zhu, and Huang}]{sqa3d}
Ma, X.; Yong, S.; Zheng, Z.; Li, Q.; Liang, Y.; Zhu, S.-C.; and Huang, S. 2023.
\newblock {SQA3D}: Situated Question Answering in {3D} Scenes.
\newblock In \emph{Proceedings of the International Conference on Learning
  Representations (ICLR)}.

\bibitem[{Paul, Patterson, and Bouguila(2026)}]{sage}
Paul, S.; Patterson, Z.; and Bouguila, N. 2026.
\newblock Point Cloud as a Foreign Language for Multi-Modal Large Language
  Model.
\newblock In \emph{Proceedings of the IEEE/CVF Conference on Computer Vision
  and Pattern Recognition (CVPR)}, 16676--16687.

\bibitem[{Rahman et~al.(2024)Rahman, Yataka, Kato, Wang, Li, Cardace, and
  Boufounos}]{rahman2024mmvr}
Rahman, M.~M.; Yataka, R.; Kato, S.; Wang, P.~P.; Li, P.; Cardace, A.; and
  Boufounos, P.~T. 2024.
\newblock {MMVR}: Millimeter-Wave Multi-View Radar Dataset and Benchmark for
  Indoor Perception.
\newblock In \emph{Proceedings of the European Conference on Computer Vision
  (ECCV)}, 306--322.

\bibitem[{Ren, Pan, and Liu(2022)}]{pointcloud_c}
Ren, J.; Pan, L.; and Liu, Z. 2022.
\newblock Benchmarking and Analyzing Point Cloud Classification under
  Corruptions.
\newblock In \emph{Proceedings of the International Conference on Machine
  Learning (ICML)}, volume 162 of \emph{Proceedings of Machine Learning
  Research}, 18559--18575. PMLR.

\bibitem[{Schumann et~al.(2021)Schumann, Hahn, Scheiner, Weishaupt, Tilly,
  Dickmann, and W{\"o}hler}]{radarscenes}
Schumann, O.; Hahn, M.; Scheiner, N.; Weishaupt, F.; Tilly, J.~F.; Dickmann,
  J.; and W{\"o}hler, C. 2021.
\newblock {RadarScenes}: A Real-World Radar Point Cloud Data Set for Automotive
  Applications.
\newblock In \emph{Proceedings of the IEEE International Conference on
  Intelligent Transportation Systems (ITSC)}, 2921--2928.

\bibitem[{Sun et~al.(2022)Sun, Zhang, Kailkhura, Yu, Xiao, and
  Mao}]{modelnet40c}
Sun, J.; Zhang, Q.; Kailkhura, B.; Yu, Z.; Xiao, C.; and Mao, Z.~M. 2022.
\newblock Benchmarking Robustness of {3D} Point Cloud Recognition Against
  Common Corruptions.
\newblock \emph{arXiv preprint arXiv:2201.12296}.

\bibitem[{Tang et~al.(2024)Tang, Han, Li, Yu, Hao, Hu, and Chen}]{minigpt3d}
Tang, Y.; Han, X.; Li, X.; Yu, Q.; Hao, Y.; Hu, L.; and Chen, M. 2024.
\newblock {MiniGPT-3D}: Efficiently Aligning {3D} Point Clouds with Large
  Language Models Using {2D} Priors.
\newblock In \emph{Proceedings of the ACM International Conference on
  Multimedia (ACM MM)}, 6617--6626.

\bibitem[{Tsuzuku, Sato, and Sugiyama(2018)}]{tsuzuku2018lipschitz}
Tsuzuku, Y.; Sato, I.; and Sugiyama, M. 2018.
\newblock Lipschitz-Margin Training: Scalable Certification of Perturbation
  Invariance for Deep Neural Networks.
\newblock In \emph{Advances in Neural Information Processing Systems
  (NeurIPS)}, volume~31, 6541--6550.

\bibitem[{Uy et~al.(2019)Uy, Pham, Hua, Nguyen, and Yeung}]{uy2019scanobjectnn}
Uy, M.~A.; Pham, Q.-H.; Hua, B.-S.; Nguyen, T.; and Yeung, S.-K. 2019.
\newblock Revisiting Point Cloud Classification: A New Benchmark Dataset and
  Classification Model on Real-World Data.
\newblock In \emph{Proceedings of the IEEE/CVF International Conference on
  Computer Vision (ICCV)}, 1588--1597.

\bibitem[{Wang et~al.(2021)Wang, Shelhamer, Liu, Olshausen, and
  Darrell}]{wang2021tent}
Wang, D.; Shelhamer, E.; Liu, S.; Olshausen, B.; and Darrell, T. 2021.
\newblock {Tent}: Fully Test-Time Adaptation by Entropy Minimization.
\newblock In \emph{Proceedings of the International Conference on Learning
  Representations (ICLR)}.

\bibitem[{Wang et~al.(2023{\natexlab{a}})Wang, Ding, Xu, Dong, Xu, Bai, and
  Li}]{wang2023adaptpoint}
Wang, J.; Ding, L.; Xu, T.; Dong, S.; Xu, X.; Bai, L.; and Li, J.
  2023{\natexlab{a}}.
\newblock Sample-Adaptive Augmentation for Point Cloud Recognition Against
  Real-World Corruptions.
\newblock In \emph{Proceedings of the IEEE/CVF International Conference on
  Computer Vision (ICCV)}, 14330--14339.

\bibitem[{Wang et~al.(2023{\natexlab{b}})Wang, Huang, Zhao, Zhang, and
  Zhao}]{chat3d}
Wang, Z.; Huang, H.; Zhao, Y.; Zhang, Z.; and Zhao, Z. 2023{\natexlab{b}}.
\newblock {Chat-3D}: Data-Efficiently Tuning Large Language Model for Universal
  Dialogue of {3D} Scenes.
\newblock \emph{arXiv preprint arXiv:2308.08769}.

\bibitem[{Xiang et~al.(2021)Xiang, Wen, Liu, Cao, Wan, Zheng, and
  Han}]{snowflakenet}
Xiang, P.; Wen, X.; Liu, Y.-S.; Cao, Y.-P.; Wan, P.; Zheng, W.; and Han, Z.
  2021.
\newblock {SnowflakeNet}: Point Cloud Completion by Snowflake Point
  Deconvolution with Skip-Transformer.
\newblock In \emph{Proceedings of the IEEE/CVF International Conference on
  Computer Vision (ICCV)}, 5499--5509.

\bibitem[{Xie et~al.(2019)Xie, Wu, van~der Maaten, Yuille, and
  He}]{xie2019feature}
Xie, C.; Wu, Y.; van~der Maaten, L.; Yuille, A.~L.; and He, K. 2019.
\newblock Feature Denoising for Improving Adversarial Robustness.
\newblock In \emph{Proceedings of the IEEE/CVF Conference on Computer Vision
  and Pattern Recognition (CVPR)}, 501--509.

\bibitem[{Xu et~al.(2024)Xu, Wang, Wang, Chen, Pang, and Lin}]{pointllm}
Xu, R.; Wang, X.; Wang, T.; Chen, Y.; Pang, J.; and Lin, D. 2024.
\newblock {PointLLM}: Empowering Large Language Models to Understand Point
  Clouds.
\newblock In \emph{Proceedings of the European Conference on Computer Vision
  (ECCV)}, 131--147.

\bibitem[{Yin, Zhou, and Kr{\"a}henb{\"u}hl(2021)}]{centerpoint}
Yin, T.; Zhou, X.; and Kr{\"a}henb{\"u}hl, P. 2021.
\newblock Center-Based {3D} Object Detection and Tracking.
\newblock In \emph{Proceedings of the IEEE/CVF Conference on Computer Vision
  and Pattern Recognition (CVPR)}, 11784--11793.

\bibitem[{Yu et~al.(2024)Yu, Huang, Zhang, Li, Tang, and Gao}]{geoformer}
Yu, J.; Huang, B.; Zhang, Y.; Li, H.; Tang, X.; and Gao, S. 2024.
\newblock {GeoFormer}: Learning Point Cloud Completion with Tri-Plane
  Integrated Transformer.
\newblock In \emph{Proceedings of the ACM International Conference on
  Multimedia (ACM MM)}, 8952--8961.

\bibitem[{Yu et~al.(2021)Yu, Rao, Wang, Liu, Lu, and Zhou}]{pointr}
Yu, X.; Rao, Y.; Wang, Z.; Liu, Z.; Lu, J.; and Zhou, J. 2021.
\newblock {PoinTr}: Diverse Point Cloud Completion with Geometry-Aware
  Transformers.
\newblock In \emph{Proceedings of the IEEE/CVF International Conference on
  Computer Vision (ICCV)}, 12498--12507.

\bibitem[{Yu et~al.(2023)Yu, Rao, Wang, Lu, and Zhou}]{adapointr}
Yu, X.; Rao, Y.; Wang, Z.; Lu, J.; and Zhou, J. 2023.
\newblock {AdaPoinTr}: Diverse Point Cloud Completion with Adaptive
  Geometry-Aware Transformers.
\newblock \emph{IEEE Transactions on Pattern Analysis and Machine Intelligence
  (TPAMI)}, 45(12): 14114--14130.

\bibitem[{Zhang et~al.(2025)Zhang, Peng, Zeng, Fang, Wang, Li, Dong, Li, Gao,
  Wang, Chen, and Li}]{the_point_vision_text}
Zhang, W.; Peng, R.; Zeng, X.; Fang, J.; Wang, Z.; Li, K.; Dong, H.; Li, W.;
  Gao, C.; Wang, X.; Chen, X.; and Li, Y. 2025.
\newblock The Point, the Vision and the Text: Does Point Cloud Boost Spatial
  Reasoning of Large Language Models? A Bias-Controlled Study.
\newblock \emph{arXiv preprint arXiv:2504.04540}.

\bibitem[{Zhu et~al.(2025)Zhu, Wang, Chen, Liu, Ye, Gu, Duan
  et~al.}]{internvl3}
Zhu, J.; Wang, W.; Chen, Z.; Liu, Z.; Ye, S.; Gu, L.; Duan, Y.; et~al. 2025.
\newblock {InternVL3}: Exploring Advanced Training and Test-Time Recipes for
  Open-Source Multimodal Models.
\newblock \emph{arXiv preprint arXiv:2504.10479}.

\end{thebibliography}
